\documentclass[10pt,twocolumn,letterpaper]{article}
\usepackage[pagenumbers]{cvpr}
\usepackage[utf8]{inputenc}
\usepackage[T1]{fontenc}
\usepackage{microtype}
\usepackage{amsmath,amssymb,amsthm}
\usepackage{graphicx}
\usepackage{booktabs}
\usepackage{multirow}
\usepackage{colortbl}
\usepackage{xcolor}
\usepackage{array}
\usepackage{url}
\definecolor{arxivblue}{rgb}{0.10,0.35,0.65}
\usepackage[breaklinks,colorlinks,allcolors=arxivblue]{hyperref}
\title{GeoLayerLast: Geometry-Guided Monocular Layer-Last Depth Estimation}
\newsavebox{\tablemeasure}
\newcommand{\FullWidthTable}[3]{\begingroup
\setlength{\tabcolsep}{0pt}
\sbox{\tablemeasure}{\begin{tabular}{@{}#2@{}}#3\end{tabular}}
\ifdim\wd\tablemeasure>\linewidth
\resizebox{\linewidth}{!}{\usebox{\tablemeasure}}
\else
\dimen0=\dimexpr\linewidth-\wd\tablemeasure\relax
\divide\dimen0 by \numexpr2*#1-2\relax
\setlength{\tabcolsep}{\dimen0}
\begin{tabular}{@{}#2@{}}#3\end{tabular}
\fi\endgroup}
\author{Jianbo Li\quad Guoqing Si$^{\dagger}$\quad Yishuai Yang$^{\dagger}$\quad Hongping Gan\quad Yilei Shi$^{*}$\\[4pt]
{\normalsize School of Software, Northwestern Polytechnical University, Xi'an, China}\\[2pt]
{\small\ttfamily lijianbooo@mail.nwpu.edu.cn\qquad yilei\_shi@nwpu.edu.cn}\\[2pt]
{\small $^{\dagger}$ denotes equal contribution.\quad $^{*}$ Corresponding author.}}

\hypersetup{pdfauthor={Jianbo Li, Guoqing Si, Yishuai Yang, Hongping Gan, Yilei Shi},pdftitle={\thetitle}}
\begin{document}
\makeatletter
\patchcmd{\@maketitle}{\vskip .375in}{\vskip -.18in}{}{\errmessage{Title offset failed}}
\patchcmd{\@maketitle}{\vspace*{24pt}}{\vspace*{10pt}}{}{\errmessage{Title gap failed}}
\patchcmd{\@maketitle}{\vspace*{12pt}}{\vspace*{2pt}}{}{\errmessage{Author gap failed}}
\makeatother
\maketitle
\begin{abstract}
A transparent object splits a scene into depth layers, and the last---the background or object inside---is what many downstream tasks need. Refraction displaces transmitted details, yet existing methods rarely combine these observations with surrounding context to recover layer-last geometry. In this paper, we propose \textbf{GeoLayerLast}, a geometry-guided framework for monocular layer-last depth estimation. Rather than re-synthesize the region or estimate depth directly, we recover layer-last features before depth decoding. We work in feature space, where the refracted observation survives as evidence and geometry links it to the scene. The Scene \& Geometry Encoder supplies scene and level conditions and an uncertainty-aware geometry prior. The Layer-Last Feature Transformer transforms hidden features through axial geometry attention and retrieves source evidence through unbalanced optimal transport.
Residual Feature Fusion combines these readings and transformed features with source features for depth decoding. We further construct GeoLayerLast-42K, about 42,000 RGB pairs with and without transparent objects across seven categories, accompanied by layer-last depth and recovery masks. On GeoLayerLast-42K, our method achieves state-of-the-art performance, reducing AbsRel by 30.8\% and RMSE by 28.4\% over fine-tuned Depth Anything V2. Synthetic and real comparisons show more continuous surfaces and fewer refractive artifacts.

\end{abstract}
\section{Introduction}
\label{sec:introduction}

A transparent object splits a scene into depth layers, and many downstream tasks need the last---the background or opaque objects inside it. Recovering this geometry supports robotic grasping and manipulation~\cite{ref011,ref015,ref010,ref009}. Retrieving a pencil from a transparent holder, for example, requires locating the pencil and the desk beneath it to plan the approach and grasp. The relevant depth must preserve opaque contents and support surfaces while excluding the designated transparent obstruction. However, the observed region contains useful scene details and refractive distortions. These details remain visible through glass, but their apparent positions can differ from the retained geometry.

Existing work handles transparent scenes through surface prediction, multi-layer estimation, or region completion. Transparent-surface methods predict glass surfaces~\cite{ref011,ref015}, including approaches that first opacify the object~\cite{ref019} or predict directly.  Multi-layer methods predict surfaces behind glass~\cite{ref010,ref009}, but correct depth ordering alone does not remove refractive distortions from the original observation. Object-removal approaches use RGB or RGB-D inpainting to fill a specified region from context~\cite{ref007,ref012,ref069}. Treating a transparent region as missing discards the observations transmitted through it. So, the remaining challenge of layer-last depth is to use surrounding context without losing these useful observations.

In this paper, we propose \textbf{GeoLayerLast}, a geometry-guided framework for monocular layer-last depth estimation. As mentioned above, refraction shifts where the surface behind a transparent object appears, yet the region still shows its edges and textures, and the surrounding context shows where the scene continues outside it. These cues are complementary, so our technical idea is to combine them together with an extra depth geometry prior to transform source features into layer-last features. During transformation, context provides scene structure, while geometry guides how features exchange information. We also read details from the original source features to keep transmitted evidence available. Fusing the transformed features and retrieved details with the source representation before decoding lets the model recover layer-last depth.

Our core module is \textit{GeoMapper}, built from \textit{Scene \& Geometry Encoder}, \textit{Layer-Last Feature Transformer}, and \textit{Residual Feature Fusion}. \textit{Scene \& Geometry Encoder} prepares hidden features, accompanied by scene, level, and geometry conditions. \textit{Layer-Last Feature Transformer} transforms hidden features through axial geometry attention and cross-level multi-head self-attention, and reads source evidence through unbalanced optimal transport (UOT). \textit{Residual Feature Fusion} adds the transformed features and retrieved evidence to the source features as residual corrections, so decoding starts from pretrained features. A LoRA-adapted DPT decoder predicts layer-last depth from the recovered features. During training, paired images without the transparent objects supply teacher features, and we jointly train GeoMapper and the decoder adapters with feature and depth supervision.

 Existing surface and multi-layer datasets, however, do not directly provide the transparent object removed RGB required to supervise our feature transformation. We therefore construct \textbf{GeoLayerLast-42K} from LayeredFlow's indoor assets~\cite{ref047}, rendering each scene twice in Blender and removing only the tansparent object in the second render. It provides about 42,000 RGB pairs with and without transparent objects across seven categories, accompanied by layer-last depth and recovery masks.

We evaluate our method on GeoLayerLast-42K and LayeredDepth-Syn. We leads all metrics on the former, reducing AbsRel by 30.8\% and RMSE by 28.4\% over fine-tuned Depth Anything V2. On the latter, we beats SeeGroup on AbsRel (20.90\% vs. 27.56\%) and nearly matches Marigold V2. Synthetic and real comparisons show more continuous surfaces and fewer refractive artifacts. Our contributions are:
\begin{itemize}
 \item We propose \textbf{GeoLayerLast}, a geometry-guided monocular layer-last depth framework that combines transmitted observations and surrounding context through feature recovery before depth decoding.
\item We design \textbf{GeoMapper} to combine Scene \& Geometry Encoder, Layer-Last Feature
Transformer, and Residual Feature Fusion for geometry-guided feature transformation and
transport-based evidence reading.
 \item We construct \textbf{GeoLayerLast-42K}, providing paired RGB with and without transparent objects, layer-last depth, and recovery masks for feature recovery supervision and evaluation.
\end{itemize}

\begin{figure*}[t]
 \centering
 \includegraphics[width=\linewidth]{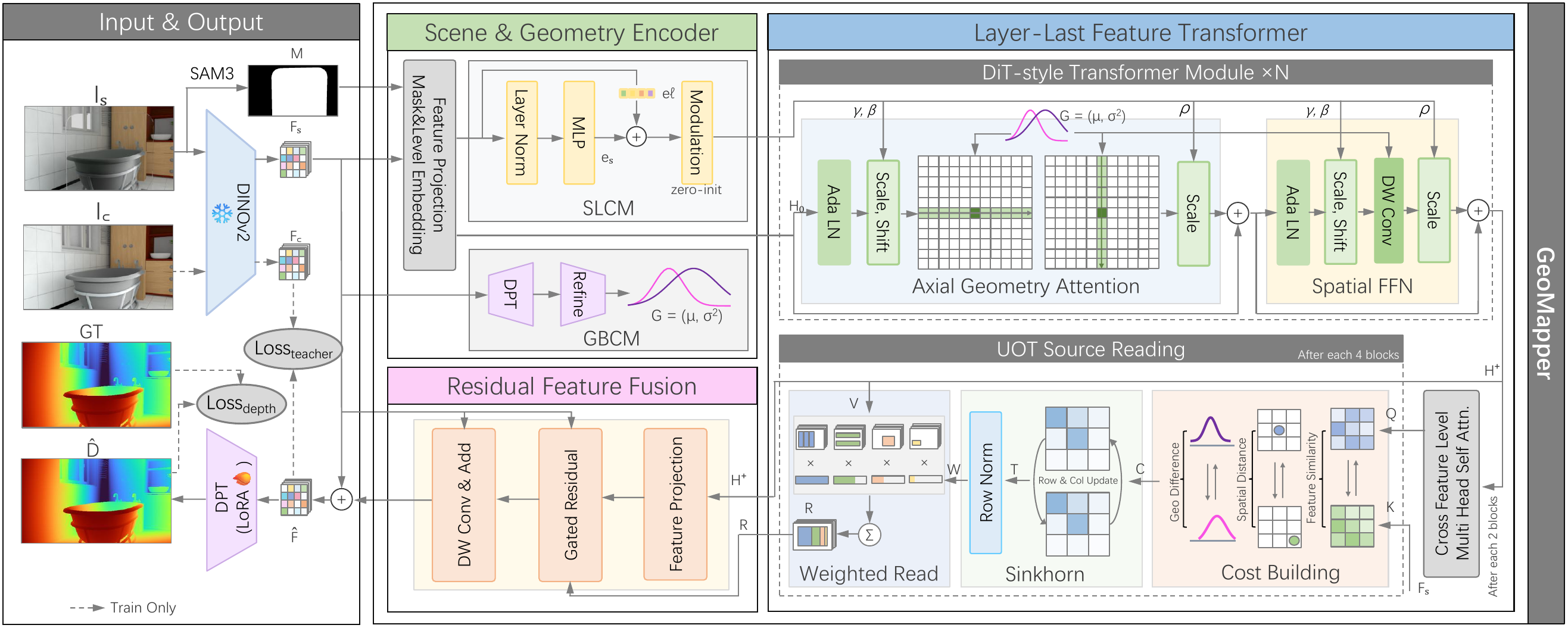}
 \caption{\textbf{Overview of GeoLayerLast.} A frozen encoder extracts source features and training-time feature teachers from paired RGB images. The Scene \& Geometry Encoder constructs scene/level conditions and an uncertainty-aware geometric prior. The Layer-Last Feature Transformer combines axial geometry attention, cross-level interaction, and UOT source reading. Residual Feature Fusion adds hidden and reading to the source features before LoRA-adapted DPT decoding. Dashed paths are used only during training.}
 \label{fig:framework}
\end{figure*}

\section{Related Work}
\label{sec:related_work}
\subsection{Monocular Depth Estimation}
\par\smallskip
\noindent\textit{Relative depth.} Discriminative methods learn transferable scene structure through mixed-dataset training~\cite{ref028}, transformer-based dense prediction~\cite{ref001}, and large-scale pseudo-labeling or distillation~\cite{ref034,ref003,ref076}. Pixel-space modeling preserves local structure~\cite{ref085}. Joint depth--ray prediction extends geometric representations across view configurations~\cite{ref075}. Generative methods transfer image priors to depth~\cite{ref035,ref053}. Flow matching accelerates prediction~\cite{ref022}, while diffusion models and transformers refine geometric detail~\cite{ref078,ref077,ref079,ref055}.

\par\smallskip
\noindent\textit{Metric depth.} Metric predictors recover depth with absolute scale. NeWCRFs uses structured depth decoding~\cite{ref029}, and ZoeDepth combines relative-depth representations with metric heads~\cite{ref030}. Metric3D and Metric3Dv2 normalize camera geometry to improve transfer across cameras~\cite{ref031,ref080}. UniDepth and UniDepthV2 jointly address camera estimation and depth prediction~\cite{ref032,ref074}. Depth Pro emphasizes sharp metric depth~\cite{ref033}, while MetricAnything scales metric pretraining with heterogeneous sources~\cite{ref020}. MoGe predicts affine-invariant point maps with unknown scale and recovers depth and camera focal length from the predicted geometry~\cite{moge2025}. MoGe-2 extends this representation to metric geometry while preserving relative shape and fine details~\cite{ref008}. GeoLayerLast adapts pretrained depth features to the retained scene after transparent-object removal.

\subsection{Depth Estimation in Transparent Scenes}
\par\smallskip
\noindent\textit{Transparent-surface depth.} These methods recover the geometry of transparent objects themselves. RGB-D approaches combine appearance and valid surrounding measurements to complete unreliable surface depth~\cite{ref011,ref013,ref014,ref017,ref016,ref052,ref021,ref018}. Real datasets and manipulation benchmarks support this task~\cite{ref015,ref037}. Monocular methods use appearance conversion~\cite{ref050} or regional guidance~\cite{ref051}. SeeClear~\cite{ref019} learns transparent-to-opaque appearance conversion from SeeClear-396k and applies an off-the-shelf depth estimator to the converted image. The pairs support opacification and transparent-surface prediction. GeoLayerLast uses transparent--removed pairs to recover layer-last depth of the retained scene, including opaque objects inside transparent containers.

\par\smallskip
\noindent\textit{Multi-layer depth.} LayeredFlow and LayeredDepth provide benchmarks for layered correspondences and depth~\cite{ref047,ref010}. Multi-label stereo and SeeGroup represent coexisting surfaces through separate predictions~\cite{ref048,ref009}. MDA models per-pixel depth ambiguity through a mixture of hypotheses and probabilities, avoiding intermediate predictions between surfaces. The transparent-object extension permits multiple active components for coexisting layers~\cite{ref023}. Reference-depth conditioning steers stereo predictions~\cite{ref025}, and visual prompting probes layer preferences in monocular models~\cite{ref026}. Multi-view reconstruction also recovers objects inside transparent containers~\cite{ref054}. Marigold V2's see-through variant directly predicts the final layer~\cite{ref055}. GeoLayerLast focuses on recovering layer-last features by matching transmitted observations with scene context before depth decoding.

\subsection{Layer-last Depth Recovery}
Inpainting fills masked regions with synthesized appearance~\cite{ref007,ref082,ref083}. RGB-D completion adds geometry~\cite{ref084,ref012,ref081}, and multi-view removal enforces consistency across views~\cite{ref073,ref071,ref072}. GeoRemover edits geometry and appearance to remove objects and their artifacts~\cite{ref069}, while amodal depth completion predicts the hidden extent of a target object~\cite{ref024}. Our target is the first retained surface after removing a designated obstruction, including opaque contents that remain, and the input region contains transmitted evidence for that geometry. GeoLayerLast uses the mask to specify the recovery region and keeps its source features for correspondence and retrieval, recovering layer-last geometry without an intermediate RGB completion step.

\label{page:related-work-end}
\newpage

\section{Methodology}
\label{sec:methodology}
GeoLayerLast combines transmitted details with surrounding context to recover layer-last features before depth decoding. Since refraction can displace observed details, we use context to guide recovery and a depth prior to match compatible source evidence. We implement this process in \emph{GeoMapper}, which aggregates context, retrieves source details, and fuses them with the original features through residual corrections. Figure~\ref{fig:framework} illustrates the pipeline.

Our framework takes an RGB image and a recovery mask predicted by SAM3~\cite{sam3} to specify the region affected by the transparent object.A frozen DINOv2 encoder~\cite{ref002} turns the RGB into features, and GeoMapper rebuilds them as if the transparent object were absent, in three stages. \emph{Scene \& Geometry Encoder} first builds the hidden state, the geometry prior and the conditions that steer the rest. \emph{Layer-Last Feature Transformer} then transforms hidden features and reads source details through unbalanced transport. Next, \emph{Residual Feature Fusion} adds the result to the original features as a correction. Finally, a LoRA-adapted DPT decoder then predicts layer-last depth, trained with teacher features from the paired image without transparent objects and ground-truth depth. The subsections below detail each stage.

\subsection{Scene \& Geometry Encoder}\label{sec:condition-construction}The Scene \& Geometry Encoder takes source features $F_s$ produced by DINOv2 and the input mask to prepare hidden features and conditions for the Layer-Last Feature Transformer. Feature Projection first maps $F_s$ into a shared hidden dimension, and Mask \& Level Embedding adds mask and level information to form $H_0$. Another two branches below process $F_s$ to produce scene and level conditions and a geometry prior.

\par\smallskip
\noindent\textit{Scene and Level Conditioning Modulation (SLCM).}
Feature information differs across scenes and encoder levels, so SLCM uses both to guide feature updates. We use Layer Norm and an MLP to extract a scene embedding $e_s$ from $F_s$, while embedding $e_\ell$ identifies level $\ell$. Modulation maps $e_s+e_\ell$ to scale $\gamma$, shift $\beta$, and residual weight $\rho$~\cite{ref004} for the DiT-style Transformer Modules in Sec.~\ref{sec:feature-transformation}. The scale and shift adjust normalized features, while $\rho$ controls the added update. Zero initialization preserves each module's input at the start of training.

\par\smallskip
\noindent\textit{Geometry Bias Conditioning Modulation (GBCM).} Features with similar appearances may describe surfaces at different depths, so appearance alone is insufficient to decide which features should exchange information. GBCM therefore decodes $F_s$ into a coarse depth map using DPT. Since this map may contain transparent-object artifacts, Refine adjusts it and predicts $G=(\mu,\sigma^2)$, where $\mu$ is the log-depth mean and $\sigma^2$ represents uncertainty. A larger depth difference discourages information exchange between two positions, while higher uncertainty weakens this restriction. Axial Geometry Attention and UOT Source Reading use $G$ to decide which positions to gather information from.

\subsection{Layer-Last Feature Transformer}
\label{sec:feature-transformation}
The Layer-Last Feature Transformer transforms $H_0$ through $N$ DiT-style Transformer Modules using the conditions and geometry prior prepared above. Hidden features are denoted by $H\in\mathbb R^{P\times d}$, with $P$ spatial positions and $d$ channels. Cross Feature Level Multi-Head Self-Attention exchanges information across levels every two modules, and UOT Source Reading reads source details every four modules. The final features $H^+$ and readings $R$ pass to Residual Feature Fusion. These operations are detailed below.

\par\smallskip
\noindent\textit{\textbf{DiT-style Transformer Module.}}
Each DiT-style Transformer Module performs the core feature transformation through Axial Geometry Attention and Spatial FFN. The former gathers information from distant positions, while the latter updates the hidden features. Before each operation, Adaptive Layer Normalization (AdaLN) uses the scale $\gamma$ and shift $\beta$ from SLCM to adjust normalized features:
\begin{equation}
\widetilde H=(1+\gamma)\odot\operatorname{LN}(H)+\beta.
\label{eq:feature-modulation}
\end{equation}
Here $\odot$ denotes element-wise multiplication. The attention and FFN branches use separate modulation parameters to adapt their inputs to the scene and encoder level. Each branch processes $\widetilde H$, scales its output by the SLCM residual weight $\rho$, and adds the result to $H$. Here, the weight $\rho$ controls how much each branch changes the input features. In particular, when $\rho=0$, the input features remain unchanged.

Axial Geometry Attention aggregates hidden features along rows and then columns~\cite{ref060,ref056}. Column attention uses features updated after row attention, allowing information to travel across the image. Queries $q$, keys $k$, and values $v$ are projected from the hidden features. Attention weights combine their similarity with spatial and geometric penalties:
\begin{equation}
A_{ij}=\operatorname{softmax}_j\left(\frac{q_i^\top k_j}{\sqrt{d_h}}-b^p_{ij}-b^g_{ij}\right).
\label{eq:geometry-attention}
\end{equation}
Here $d_h$ is the head dimension, and $i$ and $j$ are positions in the same row or column. The spatial penalty $b^p_{ij}=\lambda_p\lVert p_i-p_j\rVert^2$ uses normalized coordinates $p$. The geometric penalty is $b^g_{ij}=\lambda_g\min(g_{ij},\tau)$, where $g_{ij}=(\mu_i-\mu_j)^2/(\epsilon+\sigma_i^2+\sigma_j^2)$. Here $\epsilon$ stabilizes division, $\tau$ caps the penalty, and positive weights $\lambda_p$ and $\lambda_g$ are learned. Larger depth differences reduce attention weights, while higher uncertainty weakens this restriction. The resulting weights $A_{ij}$ are used to sum values $v_j$.

Spatial FFN further transforms the hidden features after attention aggregates context. It first applies the scale and shift from SLCM to normalized features, then uses depthwise convolution (DW Conv) to combine information from neighboring positions~\cite{ref063}. Its output is multiplied by $\rho$ and added to $H$, allowing local feature updates to depend on the scene and encoder level.

\begin{figure*}[t]
 \centering
 \includegraphics[width=\textwidth]{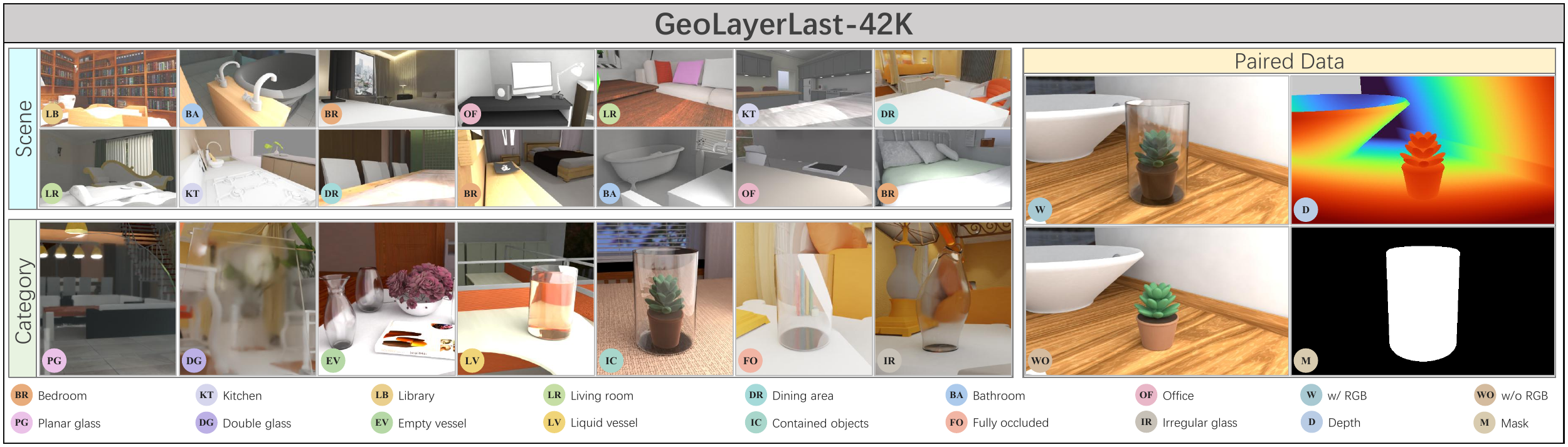}
 \caption{\textbf{GeoLayerLast-42K overview.} Left: diverse indoor scenes and seven transparent-object categories. Right: a paired example with RGB images with and without transparent objects, layer-last depth, and a recovery mask.}
 \label{fig:dataset-diversity}
\end{figure*}

\par\smallskip
\noindent\textit{Cross Feature Level Multi-Head Self-Attention.} Different encoder levels provide complementary information, so this module applies self-attention across their hidden features at each image position. Each level gathers information from the other levels, and the resulting features enter the next DiT-style Transformer Module for further transformation.

\par\smallskip
\noindent\textit{\textbf{Unbalanced Optimal Transport (UOT) Source Reading.}} Feature transformation changes $H$, then we read from unchanged source features $F_s$ to keep observed details available. Reading follows the fourth and eighth DiT-style Transformer Modules, providing details for further transformation and $R$ for Residual Feature Fusion, respectively. Each reading forms queries $Q$ from $H$, and keys $K$ and values $V$ from $F_s$. We describe below how Cost Building compares queries with keys, Sinkhorn determines how queries share source information, and Weighted Read gathers source values using the resulting weights.

Cost Building uses the spatial and geometric penalties defined above, but compares queries from $H$ with source keys from $F_s$ rather than comparing hidden features with each other:
\begin{equation}
C_{ij}=1-\bar q_i^\top\bar k_j+C^p_{ij}+C^g_{ij}.
\label{eq:uot-cost}
\end{equation}
Here $\bar q_i$ and $\bar k_j$ are unit-normalized projections, so the appearance term is cosine distance. The terms $C^p_{ij}$ and $C^g_{ij}$ follow the spatial and geometric formulas above with separately learned weights. Unlike axial attention, reading accesses source positions across the image, both inside and outside the mask. Lower costs favor more suitable sources.

Sinkhorn then converts $C$ into a transport plan $T$, where $T_{ij}$ is the amount matched between query $i$ and source $j$. Alternating row and column updates~\cite{ref067} coordinate source use across queries, while the unbalanced formulation allows less matching when evidence is limited. We use five log-domain updates with entropy regularization 0.12 and KL weight 0.8, then normalize each row:
\begin{equation}
W=\operatorname{RowNorm}(T).
\label{eq:row-normalization}
\end{equation}
Specifically, $W_{ij}=T_{ij}/(m_i+\epsilon)$, where $m_i=\sum_jT_{ij}$ and $\epsilon$ prevents division by zero. The mass $m_i$ is retained to control the reading contribution during residual fusion.

Weighted Read gathers source values using these weights:
\begin{equation}
R=WV.
\label{eq:weighted-read}
\end{equation}
Thus each query receives $R_i=\sum_jW_{ij}V_j$. The four encoder levels share $W$ but supply their own values $V$. The first reading provides details for further transformation, while the second passes $R$ to Residual Feature Fusion.

\subsection{Residual Feature Fusion}
\label{sec:feature-reconstruction}
Residual Feature Fusion combines the transformed features $H^+$ and source readings $R$ with $F_s$ for depth decoding. Since $H^+$ uses a different channel dimension, \emph{Feature Projection} maps it back to the source channels, producing $\Delta_h$. \emph{Gated Residual} compares $R$ with $F_s$ to form $\Delta_r$. \emph{DW Conv \& Add} processes neighboring source features to produce a local correction $\Delta_l$. We add these corrections to $F_s$:
\begin{equation}
\widehat F=F_s+\Delta_h+\Delta_r+\Delta_l.
\label{eq:residual-decoding}
\end{equation}
Fusion preserves the dimensions of each encoder level, so the LoRA-adapted DPT decoder can directly use $\widehat F$ to predict the final layer-last depth $\widehat D$.

\subsection{Supervision}
\label{sec:supervision}
The frozen encoder extracts teacher features $F_c$ from the paired image without transparent objects to supervise $\widehat F$. Layer-last depth $\mathrm{GT}$ supervises $\widehat D$ and geometry prior $G$. The overall training objective is:
\begin{equation}
\mathcal L=\mathcal L_{\rm depth}+\mathcal L_{\rm teacher}+\lambda_{\rm geo}\mathcal L_{\rm geo}.
\label{eq:overall-objective}
\end{equation}
\par\smallskip
\noindent\textit{Depth supervision.} $\mathcal L_{\rm depth}$ combines pointwise log-depth errors, multi-scale gradients, and local depth transport(T in Sec.~\ref{sec:ablation}). Pointwise errors are averaged separately inside and outside mask $M$, emphasizing the inside. Gradients constrain surface boundaries, while balanced Sinkhorn matches predicted and GT log-depths within $5\times5$ windows using depth and spatial costs. 
\par\smallskip
\noindent\textit{Teacher supervision.} $\mathcal L_{\rm teacher}=\lambda_f\mathcal L_{\rm align}+\lambda_r\mathcal L_{\rm relation}$. Feature alignment (F in Sec.~\ref{sec:ablation}) combines Smooth-$L_1$ and cosine errors between $\widehat F$ and $F_c$ at corresponding positions, emphasizing masked positions. Relation supervision (R in Sec.~\ref{sec:ablation}) compares pairwise cosine similarities on an $8\times8$ pooled grid to preserve feature relationships across positions, complementing the position-wise alignment.
\par\smallskip
\noindent\textit{Geometry supervision.} $\mathcal L_{\rm geo}=\frac12\langle(\mu-z)^2/\sigma^2+\log\sigma^2\rangle_{\rm valid}$, where $z$ is GT log-depth at feature resolution. This trains the depth mean and uncertainty while penalizing excessive variance. The $\lambda$ coefficients weight the terms. Invalid GT is excluded, and paired supervision and local depth transport are used only during training.

\newpage

\section{Dataset}
\label{sec:dataset}
Our feature supervision requires RGB pairs showing the same scene with and without transparent objects. However,  existing surface-depth~\cite{ref015,ref037}, multi-layer-depth~\cite{ref010}, and appearance-conversion datasets~\cite{ref019} do not directly provide. We therefore  construct \textbf{GeoLayerLast-42K} to supply these pairs, keeping opaque contents and surrounding surfaces unchanged when removing transparent objects. Each data pair includes depth of the retained scene and a mask specifying the recovery region (Fig.~\ref{fig:dataset-diversity}). Its construction covers diverse scene and object categories, paired rendering, and corresponding annotation, as detailed next.

\par\smallskip
\noindent\textit{Categories and scenes.} There are 42,000 data pairs in total, covering transparent object of seven categories: planar glass, double glass, empty vessels, liquid-filled vessels, contained opaque objects, fully occluded objects, and irregular glass. Each category contributes 6,000 pairs. Scenes come from 25 LayeredFlow environments~\cite{ref047} and five additional assets, forming 30 environment groups with 34 scene variants, including kitchens, offices, bathrooms, living rooms, bedrooms, etc.

\par\smallskip
\noindent\textit{Automated rendering.} We use a program to generate paired images automatically in Blender/Cycles. We first replace non-Lambertian materials in the original scenes with diffuse materials. The program then places objects in indoor scenes and varies the camera viewpoint, glass material, and lighting. Before rendering, it checks that the objects occupy a suitable image area. After rendering each scene, it removes only the transparent objects or liquid, then renders again under the same conditions to obtain the paired data.

\par\smallskip
\noindent\textit{Annotations.} Each pair includes two $640\times360$ RGB images, a depth map recording distances from the camera, and a mask marking the region to recover. We slightly expand the mask to cover the transparent object's boundary. Camera parameters, object categories, and rendering settings are also recorded in a JSONL file.
\begin{table*}[!t]
 \centering
 \captionsetup{skip=5pt}
 \caption{\textbf{Layer-last depth across two datasets.} GeoLayerLast-42K: log-RANSAC with Pixel-Perfect Depth clipping. LayeredDepth-Syn: linear scale--shift. $\dagger$/$\ddagger$: our additional fine-tuning on GeoLayerLast-42K/LayeredDepth-Syn. AbsRel/$\delta_k$: \%, RMSE/MAE: cm, SqRel: m, iRMSE: m$^{-1}$, SiLog: $\times100$. Best/second-best: bold/underlined. worse $\rightarrow$ better: red $\rightarrow$ green.}
 \label{tab:preliminary-comparison}
 \label{tab:layereddepth-syn-background}
 \footnotesize
 \FullWidthTable{14}{l*{13}{c}}{
  \toprule
  & \multicolumn{9}{c}{GeoLayerLast-42K} & \multicolumn{4}{c}{LayeredDepth-Syn} \\
  \cmidrule(lr){2-10}\cmidrule(lr){11-14}
  Method & AbsRel$\downarrow$ & RMSE$\downarrow$ & SiLog$\downarrow$ & iRMSE$\downarrow$ & $\delta_1\uparrow$ & SqRel$\downarrow$ & MAE$\downarrow$ & $\delta_2\uparrow$ & $\delta_3\uparrow$ & AbsRel$\downarrow$ & RMSE$\downarrow$ & $\delta_1\uparrow$ & $\delta_2\uparrow$ \\
  \midrule
  MDA (farthest expert)~\cite{ref023} & \cellcolor[HTML]{FFD0CC}31.87 & \cellcolor[HTML]{FFD0CC}85.47 & \cellcolor[HTML]{FFD0CC}47.35 & \cellcolor[HTML]{FFD0CC}3.603 & \cellcolor[HTML]{FFD0CC}49.33 & \cellcolor[HTML]{FFD0CC}0.373 & \cellcolor[HTML]{FFD0CC}60.69 & \cellcolor[HTML]{FFD0CC}61.85 & \cellcolor[HTML]{FFD0CC}69.76 & \cellcolor[HTML]{E0ECCC}24.66 & \cellcolor[HTML]{E8E5CC}69.25 & \cellcolor[HTML]{E8E5CC}70.68 & \cellcolor[HTML]{E8E5CC}85.39 \\
  GeoRemover$^{\dagger\ddagger}$~\cite{ref069} & \cellcolor[HTML]{F7D7CC}16.74 & \cellcolor[HTML]{F0DECC}34.47 & \cellcolor[HTML]{F0DECC}20.49 & \cellcolor[HTML]{E8E5CC}0.192 & \cellcolor[HTML]{F0DECC}83.69 & \cellcolor[HTML]{F7D7CC}0.133 & \cellcolor[HTML]{F7D7CC}22.29 & \cellcolor[HTML]{F7D7CC}93.02 & \cellcolor[HTML]{F0DECC}95.56 & \cellcolor[HTML]{FFD0CC}68.13 & \cellcolor[HTML]{FFD0CC}122.25 & \cellcolor[HTML]{FFD0CC}35.12 & \cellcolor[HTML]{FFD0CC}60.54 \\
  Amodal Depth Anything$^{\dagger\ddagger}$~\cite{ref024} & \cellcolor[HTML]{F0DECC}13.91 & \cellcolor[HTML]{E8E5CC}30.12 & \cellcolor[HTML]{E8E5CC}19.01 & \cellcolor[HTML]{F7D7CC}0.778 & \cellcolor[HTML]{F7D7CC}82.51 & \cellcolor[HTML]{E0ECCC}0.069 & \cellcolor[HTML]{F0DECC}20.63 & \cellcolor[HTML]{E0ECCC}94.32 & \cellcolor[HTML]{E0ECCC}98.23 & \cellcolor[HTML]{F7D7CC}35.69 & \cellcolor[HTML]{F7D7CC}85.14 & \cellcolor[HTML]{F7D7CC}52.44 & \cellcolor[HTML]{F7D7CC}78.45 \\
  SeeGroup~\cite{ref009} & \cellcolor[HTML]{E8E5CC}13.71 & \cellcolor[HTML]{E0ECCC}29.96 & \cellcolor[HTML]{E0ECCC}18.29 & \cellcolor[HTML]{E0ECCC}0.182 & \cellcolor[HTML]{E8E5CC}83.87 & \cellcolor[HTML]{F0DECC}0.075 & \cellcolor[HTML]{E8E5CC}20.61 & \cellcolor[HTML]{E8E5CC}94.13 & \cellcolor[HTML]{E8E5CC}97.30 & \cellcolor[HTML]{F0DECC}27.56 & \cellcolor[HTML]{E0ECCC}64.11 & \cellcolor[HTML]{D9F3CC}\underline{75.51} & \cellcolor[HTML]{E0ECCC}88.66 \\
  Marigold V2 (see-through)~\cite{ref055} & \cellcolor[HTML]{E0ECCC}11.28 & \cellcolor[HTML]{F7D7CC}36.43 & \cellcolor[HTML]{F7D7CC}22.67 & \cellcolor[HTML]{F0DECC}0.384 & \cellcolor[HTML]{E0ECCC}87.88 & \cellcolor[HTML]{E8E5CC}0.072 & \cellcolor[HTML]{E0ECCC}19.53 & \cellcolor[HTML]{F0DECC}93.27 & \cellcolor[HTML]{F7D7CC}95.14 & \cellcolor[HTML]{D1FACC}\textbf{15.88} & \cellcolor[HTML]{D1FACC}\textbf{57.64} & \cellcolor[HTML]{D1FACC}\textbf{77.04} & \cellcolor[HTML]{D1FACC}\textbf{90.40} \\
  DA V2$^{\dagger\ddagger}$~\cite{ref003} & \cellcolor[HTML]{D9F3CC}\underline{8.93} & \cellcolor[HTML]{D9F3CC}\underline{22.49} & \cellcolor[HTML]{D9F3CC}\underline{13.33} & \cellcolor[HTML]{D9F3CC}\underline{0.120} & \cellcolor[HTML]{D9F3CC}\underline{91.02} & \cellcolor[HTML]{D9F3CC}\underline{0.033} & \cellcolor[HTML]{D9F3CC}\underline{14.66} & \cellcolor[HTML]{D9F3CC}\underline{97.84} & \cellcolor[HTML]{D9F3CC}\underline{99.45} & \cellcolor[HTML]{E8E5CC}26.91 & \cellcolor[HTML]{F0DECC}73.16 & \cellcolor[HTML]{F0DECC}61.23 & \cellcolor[HTML]{F0DECC}84.89 \\
  \midrule
  GeoLayerLast (Ours)${\ddagger}$ & \cellcolor[HTML]{D1FACC}\textbf{6.18} & \cellcolor[HTML]{D1FACC}\textbf{16.10} & \cellcolor[HTML]{D1FACC}\textbf{9.90} & \cellcolor[HTML]{D1FACC}\textbf{0.103} & \cellcolor[HTML]{D1FACC}\textbf{95.61} & \cellcolor[HTML]{D1FACC}\textbf{0.020} & \cellcolor[HTML]{D1FACC}\textbf{9.86} & \cellcolor[HTML]{D1FACC}\textbf{98.72} & \cellcolor[HTML]{D1FACC}\textbf{99.54} & \cellcolor[HTML]{D9F3CC}\underline{20.90} & \cellcolor[HTML]{D9F3CC}\underline{60.28} & \cellcolor[HTML]{E0ECCC}73.40 & \cellcolor[HTML]{D9F3CC}\underline{89.44} \\
  \bottomrule
 }
 \par\smallskip
 \begingroup
 \normalsize
 \captionsetup{type=figure}
 \centering
 \includegraphics[width=\linewidth,clip]{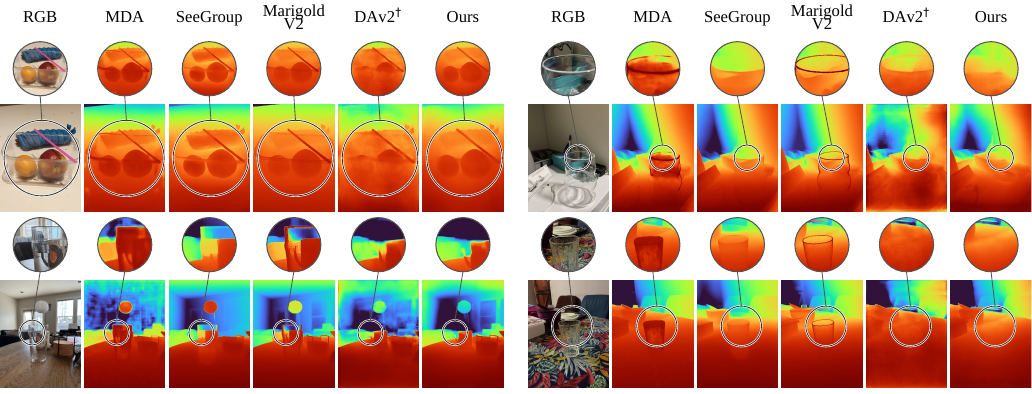}
 \caption{\textbf{Real-world layer-last depth.} GeoLayerLast suppresses glass-surface artifacts while preserving background structure and visible opaque contents.}
 \label{fig:qualitative-real}
 \endgroup
\end{table*}

\newpage
\captionsetup{skip=5pt}
\setlength{\textfloatsep}{10pt plus 1pt minus 2pt}
\setlength{\floatsep}{7pt plus 1pt minus 2pt}
\section{Experiments}
\label{sec:experiments}
\begin{figure*}[!t]
 \centering
 \includegraphics[width=\linewidth,clip]{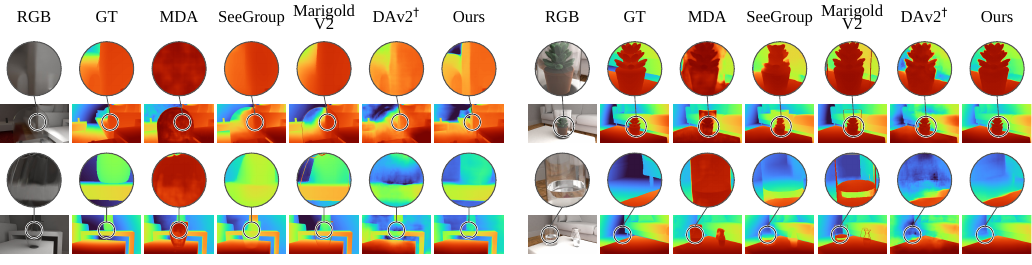}
 \caption{\textbf{Synthetic layer-last depth.} GeoLayerLast recovers continuous surfaces and sharp retained-object boundaries.}
 \label{fig:qualitative-comparison}
\end{figure*}
\setlength{\textfloatsep}{8pt plus 1pt minus 1pt}
\setlength{\floatsep}{6pt plus 1pt minus 1pt}

\subsection{Experimental Setup}
\noindent\textit{Dataset split.} We divide GeoLayerLast-42K into 37,800 training pairs, 2,100 validation pairs, and 2,100 test pairs. Each of the seven categories contributes 5,400/300/300 pairs, respectively. Scenes are kept separate across splits.

\par\smallskip
\noindent\textit{Implementation details.} We use PyTorch and the Hypersim metric checkpoint of Depth Anything V2 with a DINOv2 ViT-L/14 encoder. Inputs are resized and padded to $644\times644$. GeoMapper has eight DiT-style blocks with 512 hidden channels and eight attention heads. We freeze the encoder and base decoder, training only GeoMapper and rank-16 decoder LoRA adapters on one RTX PRO 6000 Blackwell GPU for 35,460 updates. AdamW uses an effective batch size of 32, weight decay of 0.01, and learning rates of $10^{-4}$/$10^{-5}$ for GeoMapper/LoRA. A 200-update linear warmup precedes cosine decay. We maintain an exponential moving average (EMA) with a maximum decay of 0.999 and select the EMA checkpoint with the lowest validation AbsRel.

\subsection{Evaluation}

We compare methods on GeoLayerLast-42K and LayeredDepth-Syn. For a fair comparison, we fine-tune DAv2, ADA, and GeoRemover on both datasets, and further adapt GeoLayerLast to LayeredDepth-Syn using the provided depth annotations. For methods predicting multiple layers, we select the farthest layer.

 LayeredDepth-Syn provides multiple depth layers rather than paired images with transparent objects removed. We therefore use the last valid layer at each pixel as ground truth to approximate the retained-scene depth, on which we then fine-tune only the decoder's LoRA adapters for 30 epochs.

We report absolute and squared relative errors (AbsRel/SqRel), root mean squared error (RMSE), mean absolute error (MAE), inverse-depth RMSE (iRMSE), scale-invariant logarithmic error (SiLog), and threshold accuracy ($\delta_k$). AbsRel and SqRel normalize absolute and squared errors by ground-truth depth. RMSE and MAE measure depth differences, while iRMSE measures inverse-depth differences. SiLog is $100$ times the standard deviation of log-depth differences. $\delta_k$ measures the percentage of pixels satisfying $\max(\widehat D/D,D/\widehat D)<1.25^k$ for $k=1,2,3$, where $D$ and $\widehat D$ denote ground-truth and predicted depth. Scores are computed over valid pixels in each recovery region and averaged across images. Lower errors and higher $\delta_k$ indicate better performance. We present quantitative and qualitative comparisons below.

\subsubsection{Quantitative Comparison}

\noindent\textit{On GeoLayerLast-42K.} We use the test split defined in Sec.~5.1 and evaluate all methods with log-RANSAC alignment under the Pixel-Perfect Depth (PPD) protocol~\cite{ref079}. GeoLayerLast achieves the best results across all reported metrics (Table~\ref{tab:preliminary-comparison}). Compared with fine-tuned DAv2, it reduces AbsRel from 8.93\% to 6.18\% and RMSE from 22.49 to 16.10\,cm, corresponding to reductions of 30.8\% and 28.4\%. Meanwhile, $\delta_1$ increases from 91.02\% to 95.61\%. These gains are consistent with our design that geometric guidance helps aggregate compatible scene context, while source reading retrieves transmitted details that remain useful despite refraction. Their combination supports recovery of both surface structure and local detail, with the contribution of each examined in the ablations below.

\par\smallskip
\noindent\textit{On LayeredDepth-Syn.} We use the official validation set and apply linear scale-and-shift alignment. GeoLayerLast reduces AbsRel from SeeGroup's 27.56\% to 20.90\% and RMSE from 64.11 to 60.28\,cm, although $\delta_1$ is lower (73.40\% versus 75.51\%). We evaluate Marigold V2's released Uniform-layered checkpoint under the same protocol because its published results use a different target and alignment. Marigold V2 remains more accurate, while GeoLayerLast approaches its RMSE of 57.64\,cm with about 1/55 as many parameters. This result also shows that the learned feature recovery can be adapted to a dataset by fine-tuning only the decoder's LoRA adapters. Keeping GeoMapper fixed during adaptation demonstrates a high degree of reusability.

\begin{table}[!t]
 \centering
 \caption{\textbf{Inference efficiency.} Parameters include frozen weights. FLOPs and CPU/GPU latency exclude the image encoder. FLOPs count a multiply--add as two operations at batch one.}
 \label{tab:inference-efficiency}
 \footnotesize
 \setlength{\tabcolsep}{2pt}
 \FullWidthTable{5}{lccc>{\columncolor{white}[\tabcolsep][0pt]}c}{
  \toprule
  Method & \shortstack{GPU\\(ms)$\downarrow$} & \shortstack{FLOPs\\(T)$\downarrow$} & \shortstack{\#Param\\(M)$\downarrow$} & \shortstack{CPU\\(s)$\downarrow$} \\
  \midrule
  Marigold V2 & \cellcolor[HTML]{FFD0CC}1122.0 & \cellcolor[HTML]{FFD0CC}36.88 & \cellcolor[HTML]{FFD0CC}21409.07 & \cellcolor[HTML]{FFD0CC}26.35 \\ 
  SeeGroup & \cellcolor[HTML]{E8E5CC}\underline{377.0} & \cellcolor[HTML]{E8E5CC}\underline{2.33} & \cellcolor[HTML]{D1FACC}\textbf{356.26} & \cellcolor[HTML]{E8E5CC}\underline{6.83} \\ 
  GeoLayerLast & \cellcolor[HTML]{D1FACC}\textbf{308.0} & \cellcolor[HTML]{D1FACC}\textbf{1.51} & \cellcolor[HTML]{E8E5CC}\underline{391.75} & \cellcolor[HTML]{D1FACC}\textbf{5.79} \\ 
  \bottomrule
 }
\end{table}

\par\smallskip
\noindent\textit{Inference efficiency.} We measure batch-one inference on an RTX PRO 6000 Blackwell GPU and Xeon 8470Q CPU at $644\times644$ input resolution. GeoLayerLast requires 308.0\,ms and 1.51\,T FLOPs, compared with SeeGroup's 377.0\,ms and 2.33\,T FLOPs (Table~\ref{tab:inference-efficiency}). This gives 18.3\% lower latency and 35.2\% fewer FLOPs. These savings come from recovering features with a compact GeoMapper and reusing the same DPT weights for depth-prior prediction and final decoding. Axial attention and source reading from pooled features also limit computation while retaining access to context across the image.

\subsubsection{Qualitative Comparison}

On real-world scenes (Fig.~\ref{fig:qualitative-real}), GeoLayerLast preserves opaque contents while reducing glass-rim and enclosure artifacts. Recovered surfaces also connect more smoothly to the surrounding scene. Synthetic comparisons (Fig.~\ref{fig:qualitative-comparison}) also show more continuous surfaces and clearer retained-object boundaries, whereas Marigold V2 and SeeGroup sometimes retain vessel-shaped contours or distort surfaces behind glass. These results further support our architectural design, where geometry-guided feature transformation and source reading work together to recover continuous surfaces while preserving retained-object details.

\subsection{Ablation Studies}
\setcounter{topnumber}{2}
\label{sec:ablation}
We ablate recovery components and training objectives using the same training updates and data split. Each variant changes only the indicated component or objective.
\begin{table}[t]
 \centering
 \caption{\textbf{Recovery design ablations.} w/o mask is retrained. w/o mask dilation uses test-time erosion. Bold/underline: best/second. worse $\rightarrow$ better: red $\rightarrow$ green.}
 \label{tab:ablation-main}
 \small
 \setlength{\tabcolsep}{3pt}
 \FullWidthTable{4}{lcc>{\columncolor{white}[\tabcolsep][0pt]}c}{
  \toprule
  Method variant & AbsRel$\downarrow$ & RMSE$\downarrow$ & $\delta_1\uparrow$ \\
  \midrule
  \multicolumn{4}{c}{\textbf{Alternative recovery pipeline}} \\
  LaMa $\rightarrow$ frozen DAv2 & \cellcolor[HTML]{FFD0CC}16.51 & \cellcolor[HTML]{FFD0CC}32.38 & \cellcolor[HTML]{FFD0CC}85.37 \\
  \midrule
  \multicolumn{4}{c}{\textbf{Mask input}} \\
  w/o mask & \cellcolor[HTML]{FCD3CC}8.41 & \cellcolor[HTML]{FCD3CC}22.32 & \cellcolor[HTML]{F8D6CC}92.36 \\
  w/o mask dilation & \cellcolor[HTML]{D4F7CC}\underline{6.28} & \cellcolor[HTML]{D4F7CC}\underline{16.91} & \cellcolor[HTML]{D4F7CC}\underline{95.34} \\
  \midrule
  \multicolumn{4}{c}{\textbf{Conditioning and cross-level interaction}} \\
  w/o CrossLevelMHA & \cellcolor[HTML]{F8D6CC}8.33 & \cellcolor[HTML]{F8D6CC}22.15 & \cellcolor[HTML]{FCD3CC}90.72 \\
  w/o scene and level cond. & \cellcolor[HTML]{F5D9CC}7.84 & \cellcolor[HTML]{F5D9CC}20.32 & \cellcolor[HTML]{F2DCCC}93.30 \\
  w/o scene conditioning & \cellcolor[HTML]{F2DCCC}7.56 & \cellcolor[HTML]{EFDFCC}19.69 & \cellcolor[HTML]{EFDFCC}93.45 \\
  w/o level conditioning & \cellcolor[HTML]{E5E8CC}7.25 & \cellcolor[HTML]{DEEECC}18.93 & \cellcolor[HTML]{E8E5CC}93.80 \\
  \midrule
  \multicolumn{4}{c}{\textbf{Axial geometry attention}} \\
  w/o geometry bias & \cellcolor[HTML]{EFDFCC}7.36 & \cellcolor[HTML]{E8E5CC}19.24 & \cellcolor[HTML]{EBE2CC}93.78 \\
  w/o prior refinement & \cellcolor[HTML]{E8E5CC}7.28 & \cellcolor[HTML]{E1EBCC}18.97 & \cellcolor[HTML]{E5E8CC}93.82 \\
  w/o row attention & \cellcolor[HTML]{EBE2CC}7.31 & \cellcolor[HTML]{EBE2CC}19.27 & \cellcolor[HTML]{E1EBCC}93.86 \\
  w/o column attention & \cellcolor[HTML]{E1EBCC}7.21 & \cellcolor[HTML]{E5E8CC}18.98 & \cellcolor[HTML]{DEEECC}93.98 \\
  Replace with full attention & \cellcolor[HTML]{DBF1CC}6.87 & \cellcolor[HTML]{D8F4CC}18.54 & \cellcolor[HTML]{DBF1CC}94.36 \\
  \midrule
  \multicolumn{4}{c}{\textbf{Source feature reading}} \\
  w/o source reading & \cellcolor[HTML]{DEEECC}7.20 & \cellcolor[HTML]{F2DCCC}19.86 & \cellcolor[HTML]{F5D9CC}93.16 \\
  Replace with Softmax & \cellcolor[HTML]{D8F4CC}6.65 & \cellcolor[HTML]{DBF1CC}18.84 & \cellcolor[HTML]{D8F4CC}94.79 \\
  \midrule
  \textbf{Full model (Ours)} & \cellcolor[HTML]{D1FACC}\textbf{6.18} & \cellcolor[HTML]{D1FACC}\textbf{16.10} & \cellcolor[HTML]{D1FACC}\textbf{95.61} \\
  \bottomrule
 }
\end{table}

\par\smallskip
\noindent\textit{Alternative recovery pipeline.} LaMa $\rightarrow$ frozen DAv2 replaces feature recovery with RGB inpainting followed by depth prediction. It gives 16.51\% AbsRel and 32.38\,cm RMSE, versus 6.18\% and 16.10\,cm for our model (Table~\ref{tab:ablation-main}), supporting direct feature recovery that retains transmitted evidence from the observation.

\par\smallskip
\noindent\textit{Mask input.} Retraining without the mask increases AbsRel to 8.41\% and RMSE to 22.32\,cm, supporting explicit guidance on where to recover features. Removing mask dilation slightly increases AbsRel to 6.28\%, suggesting a benefit from covering boundary artifacts.

\par\smallskip
\noindent\textit{Conditioning and cross-level interaction.} Removing scene conditioning, level conditioning, or both raises AbsRel to 7.56\%, 7.25\%, and 7.84\%, respectively. Removing CrossLevel gives 8.33\%. These results support conditioning updates on the scene and encoder level, together with cross feature level multihead self attention that combines their complementary information.

\par\smallskip
\noindent\textit{Axial geometry attention.} Removing geometry bias or prior refinement raises AbsRel to 7.36\% or 7.28\%. Removing either attention axis also degrades recovery. Full attention gives 6.87\%, versus 6.18\% for our model. These comparisons support using the refined depth prior to guide context selection and successive row and column attention to propagate information across the image.

\par\smallskip
\noindent\textit{Source feature reading.} Removing source reading increases AbsRel to 7.20\%, showing that context aggregation benefits from continued access to observed details. Replacing UOT with Softmax gives 6.65\% and worsens all three metrics, supporting coordinated source matching across queries.

\begin{table}[t]
 \centering
 \caption{\textbf{Training objectives.} Base: depth, multi-scale gradients, and geometry NLL. F/R/T: feature/relation/local depth transport. Bold/underline: best/second. worse $\rightarrow$ better: red $\rightarrow$ green.}
 \label{tab:ablation-loss}
 \small
 \setlength{\tabcolsep}{3pt}
 \FullWidthTable{7}{cccccc>{\columncolor{white}[\tabcolsep][0pt]}c}{
  \toprule
  Base & F & R & T & AbsRel$\downarrow$ & RMSE$\downarrow$ & $\delta_1\uparrow$ \\
  \midrule
  $\checkmark$ & --- & --- & --- & \cellcolor[HTML]{FFD0CC}7.60 & \cellcolor[HTML]{FFD0CC}19.43 & \cellcolor[HTML]{FFD0CC}93.49 \\
  $\checkmark$ & $\checkmark$ & --- & --- & \cellcolor[HTML]{F4DACC}7.33 & \cellcolor[HTML]{E8E5CC}19.00 & \cellcolor[HTML]{F4DACC}93.81 \\
  $\checkmark$ & $\checkmark$ & $\checkmark$ & --- & \cellcolor[HTML]{DCF0CC}\underline{6.39} & \cellcolor[HTML]{F4DACC}19.30 & \cellcolor[HTML]{E8E5CC}94.65 \\
  $\checkmark$ & $\checkmark$ & --- & $\checkmark$ & \cellcolor[HTML]{E8E5CC}6.75 & \cellcolor[HTML]{DCF0CC}\underline{18.94} & \cellcolor[HTML]{DCF0CC}\underline{94.92} \\
  $\checkmark$ & $\checkmark$ & $\checkmark$ & $\checkmark$ & \cellcolor[HTML]{D1FACC}\textbf{6.18} & \cellcolor[HTML]{D1FACC}\textbf{16.10} & \cellcolor[HTML]{D1FACC}\textbf{95.61} \\
  \bottomrule
 }
\end{table}

\par\smallskip
\noindent\textit{Training objectives.} Adding feature alignment (F) to Base reduces AbsRel from 7.60\% to 7.33\%. Adding relation supervision (R) or local depth transport (T) to Base+F further reduces it to 6.39\% or 6.75\%, respectively. Base+F+R+T performs best across all three metrics (Table~\ref{tab:ablation-loss}). This supports combining feature alignment with constraints on feature similarities and local depth distributions, rather than supervising individual feature values alone.

\subsection{Failure Cases}
\label{sec:failure-cases}
\begin{figure}[!t]
 \centering
 \includegraphics[width=.90\linewidth]{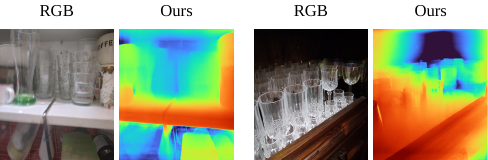}
 \caption{\textbf{Failure cases in complex scenes.} Each pair shows RGB and our prediction. Residual vessel contours remain among overlapping or densely arranged glass objects.}
 \label{fig:failure-cases}
\end{figure}
GeoLayerLast can retain vessel-shaped depth structures in complex transparent scenes (Fig.~\ref{fig:failure-cases}). Overlapping or densely arranged glass objects can obscure or distort transmitted details, leaving insufficient evidence to recover the retained surfaces. Additionally, during residual fusion, incompatibility between transformed features inside the mask and unchanged source features outside it may also produce depth discontinuities near the mask boundary.

\section{Conclusion}
\label{sec:conclusion}
We present GeoLayerLast, a framework that combines transmitted evidence and scene context through feature recovery for monocular layer-last depth estimation. We construct GeoLayerLast-42K, providing RGB with and without transparent objects, and experiments show leading accuracy on this dataset and results on LayeredDepth-Syn. Ablations support geometric conditioning and source reading, while comparisons show reduced glass artifacts and preserved contents. However, the framework requires a mask and struggles with overlapping transparent objects and limited transmitted evidence. Future work targets region identification and better depth recovery.

\clearpage
\label{page:references-start}
\section*{LLM Usage Statement}
\begingroup
\raggedright
OpenAI ChatGPT and DeepSeek assisted with architecture implementation, debugging, figure preparation, and manuscript drafting, editing, and translation. The authors reviewed all outputs and take full responsibility for the methods, results, citations, and final text.\par
\endgroup
{\small
\bibliographystyle{ieeenat_fullname}
\bibliography{references}

@inproceedings{ref001,
  url = {https://arxiv.org/abs/2103.13413},
  title = {{Vision Transformers for Dense Prediction}},
  author = {René Ranftl and Alexey Bochkovskiy and Vladlen Koltun},
  booktitle = {Proceedings of the IEEE/CVF International Conference on Computer Vision},
  year = {2021},
  pages = {12179--12188},
}

@article{ref002,
  author = {Maxime Oquab and others},
  url = {https://arxiv.org/abs/2304.07193},
  title = {{DINOv2: Learning Robust Visual Features without Supervision}},
  journal = {Transactions on Machine Learning Research},
  year = {2024},
}

@inproceedings{ref003,
  title = {{Depth Anything V2}},
  author = {Lihe Yang and others},
  url = {https://arxiv.org/abs/2406.09414},
  booktitle = {Advances in Neural Information Processing Systems},
  year = {2024},
}

@inproceedings{ref004,
  author = {William Peebles and Saining Xie},
  year = {2023},
  url = {https://doi.org/10.1109/ICCV51070.2023.00387},
  doi = {10.1109/ICCV51070.2023.00387},
  booktitle = {Proceedings of the IEEE/CVF International Conference on Computer Vision},
  title = {{Scalable Diffusion Models with Transformers}},
}

@inproceedings{ref007,
  author = {Roman Suvorov and others},
  url = {https://arxiv.org/abs/2109.07161},
  title = {{Resolution-Robust Large Mask Inpainting with Fourier Convolutions}},
  booktitle = {Proceedings of the IEEE/CVF Winter Conference on Applications of Computer Vision},
  year = {2022},
  pages = {2149--2159},
}

@inproceedings{ref008,
  title = {{MoGe-2: Accurate Monocular Geometry with Metric Scale and Sharp Details}},
  author = {Ruicheng Wang and Sicheng Xu and Yue Dong and Yu Deng and Jianfeng Xiang and Zelong Lv and Guangzhong Sun and Xin Tong and Jiaolong Yang},
  url = {https://arxiv.org/abs/2507.02546},
  year = {2025},
  booktitle = {Advances in Neural Information Processing Systems},
}

@inproceedings{ref009,
  title = {{SeeGroup: Multi-Layer Depth Estimation of Transparent Surfaces via Self-Determined Grouping}},
  year = {2026},
  booktitle = {Proceedings of the IEEE/CVF Conference on Computer Vision and Pattern Recognition},
  url = {https://openaccess.thecvf.com/content/CVPR2026/html/Wen_SeeGroup_Multi-Layer_Depth_Estimation_of_Transparent_Surfaces_via_Self-Determined_Grouping_CVPR_2026_paper.html},
  author = {Hongyu Wen and Jia Deng},
  pages = {7299--7309},
}

@inproceedings{ref010,
  title = {{Seeing and Seeing Through the Glass: Real and Synthetic Data for Multi-Layer Depth Estimation}},
  author = {Hongyu Wen and Yiming Zuo and Venkat Subramanian and Patrick Chen and Jia Deng},
  year = {2025},
  url = {https://arxiv.org/abs/2503.11633},
  eprint = {2503.11633},
  archivePrefix = {arXiv},
  booktitle = {Proceedings of the IEEE/CVF International Conference on Computer Vision},
}

@inproceedings{ref011,
  author = {Shreeyak S. Sajjan and Matthew Moore and Mike Pan and Ganesh Nagaraja and Johnny Lee and Andy Zeng and Shuran Song},
  url = {https://arxiv.org/abs/1910.02550},
  doi = {10.1109/ICRA40945.2020.9197518},
  title = {{ClearGrasp: 3D Shape Estimation of Transparent Objects for Manipulation}},
  booktitle = {IEEE International Conference on Robotics and Automation},
  year = {2020},
}

@inproceedings{ref012,
  title = {{DeepDR: Deep Structure-Aware RGB-D Inpainting for Diminished Reality}},
  author = {Christina Gsaxner and Shohei Mori and Dieter Schmalstieg and Jan Egger and Gerhard Paar and Werner Bailer and Denis Kalkofen},
  year = {2024},
  url = {https://arxiv.org/abs/2312.00532},
  eprint = {2312.00532},
  archivePrefix = {arXiv},
  doi = {10.1109/3DV62453.2024.00037},
  booktitle = {International Conference on 3D Vision},
}

@inproceedings{ref013,
  author = {Kang Chen and Shaochen Wang and Beihao Xia and Dongxu Li and Zhen Kan and Bin Li},
  title = {{TODE-Trans: Transparent Object Depth Estimation with Transformer}},
  booktitle = {IEEE International Conference on Robotics and Automation},
  year = {2023},
  url = {https://ieeexplore.ieee.org/abstract/document/10160537},
}

@inproceedings{ref014,
  url = {https://arxiv.org/abs/2110.00087},
  author = {Haoping Xu and Yi Ru Wang and Sagi Eppel and Alàn Aspuru-Guzik and Florian Shkurti and Animesh Garg},
  year = {2022},
  title = {{Seeing Glass: Joint Point-Cloud and Depth Completion for Transparent Objects}},
  booktitle = {Proceedings of the 5th Conference on Robot Learning},
  pages = {827--838},
  volume = {164},
}

@article{ref015,
  title = {{TransCG: A Large-Scale Real-World Dataset for Transparent Object Depth Completion and a Grasping Baseline}},
  author = {Hongjie Fang and Hao-Shu Fang and Sheng Xu and Cewu Lu},
  url = {https://arxiv.org/abs/2202.08471},
  journal = {IEEE Robotics and Automation Letters},
  volume = {7},
  number = {3},
  doi = {10.1109/LRA.2022.3183256},
  year = {2022},
}

@article{ref016,
  url = {https://arxiv.org/abs/2307.12274},
  author = {Tianan Li and Zhehan Chen and Huan Liu and Chen Wang},
  title = {{FDCT: Fast Depth Completion for Transparent Objects}},
  journal = {IEEE Robotics and Automation Letters},
  doi = {10.1109/LRA.2023.3300544},
  year = {2023},
}

@article{ref017,
  title = {{TDCNet: Transparent Objects Depth Completion with CNN-Transformer Dual-Branch Parallel Network}},
  year = {2025},
  url = {https://ieeexplore.ieee.org/document/11134066/},
  author = {Xianghui Fan and Chao Ye and Anping Deng and Xiaotian Wu and Mengyang Pan and Hang Yang},
  journal = {IEEE Sensors Journal},
  volume = {25},
  number = {19},
  pages = {36629--36641},
  doi = {10.1109/JSEN.2025.3599381},
}

@article{ref018,
  url = {https://arxiv.org/abs/2508.02507},
  author = {Yaofeng Cheng and Xinkai Gao and Sen Zhang and Chao Zeng and Fusheng Zha and Lining Sun and Chenguang Yang},
  title = {{Rethinking Transparent Object Grasping: Depth Completion with Monocular Depth Estimation and Instance Mask}},
  journal = {IEEE Robotics and Automation Letters},
  year = {2026},
  volume = {11},
  number = {5},
  pages = {5510--5517},
  doi = {10.1109/LRA.2026.3673898},
}

@inproceedings{ref019,
  title = {{SeeClear: Reliable Transparent Object Depth Estimation via Generative Opacification}},
  year = {2026},
  url = {https://arxiv.org/abs/2603.19547},
  author = {Xiaoying Wang and Yumeng He and Jingkai Shi and Jiayin Lu and Yin Yang and Ying Jiang and Chenfanfu Jiang},
  booktitle = {European Conference on Computer Vision},
}

@inproceedings{ref020,
  title = {{MetricAnything: Scaling Metric Depth Pretraining with Noisy Heterogeneous Sources}},
  year = {2026},
  url = {https://arxiv.org/abs/2601.22054},
  author = {Baorui Ma and Jiahui Yang and Donglin Di and Xuancheng Zhang and Jianxun Cui and Hao Li and Yan Xie and Wei Chen},
  booktitle = {European Conference on Computer Vision},
}

@article{ref021,
  url = {https://arxiv.org/abs/2410.08567},
  author = {Tianyu Sun and Dingchang Hu and Yixiang Dai and Guijin Wang},
  title = {{Diffusion-Based Depth Inpainting for Transparent and Reflective Objects}},
  journal = {IEEE Transactions on Circuits and Systems for Video Technology},
  year = {2024},
  doi = {10.1109/TCSVT.2024.3434740},
}

@inproceedings{ref022,
  author = {Ming Gui and Johannes Schusterbauer and Ulrich Prestel and Pingchuan Ma and Dmytro Kotovenko and Olga Grebenkova and Stefan Andreas Baumann and Vincent Tao Hu and Björn Ommer},
  url = {https://arxiv.org/abs/2403.13788},
  title = {{DepthFM: Fast Monocular Depth Estimation with Flow Matching}},
  booktitle = {Proceedings of the AAAI Conference on Artificial Intelligence},
  year = {2025},
}

@article{ref023,
  title = {{Modeling Depth Ambiguity: A Mixture-Density Representation for Flying-Point-Free Depth Estimation}},
  author = {Siyuan Bian and Congrong Xu and Jun Gao},
  year = {2026},
  url = {https://arxiv.org/abs/2606.02552},
  eprint = {2606.02552},
  archivePrefix = {arXiv},
  howpublished = {arXiv preprint, 2026},
  journal = {arXiv preprint arXiv:2606.02552},
}

@inproceedings{ref024,
  url = {https://arxiv.org/abs/2412.02336},
  author = {Zhenyu Li and Mykola Lavreniuk and Jian Shi and Shariq Farooq Bhat and Peter Wonka},
  title = {{Amodal Depth Anything: Amodal Depth Estimation in the Wild}},
  booktitle = {Proceedings of the IEEE/CVF International Conference on Computer Vision},
  year = {2025},
  pages = {9673--9682},
}

@inproceedings{ref025,
  title = {{DepthFocus: Controllable Depth Estimation for See-Through Scenes}},
  url = {https://arxiv.org/abs/2511.16993},
  author = {Junhong Min and Jimin Kim and Minwook Kim and Cheol-Hui Min and Youngpil Jeon and Minyong Choi},
  booktitle = {Proceedings of the IEEE/CVF Conference on Computer Vision and Pattern Recognition},
  year = {2026},
}

@inproceedings{ref026,
  title = {{One Scene, Two Depths: Probing Geometric Ambiguity in Monocular Foundation Models}},
  year = {2026},
  url = {https://arxiv.org/abs/2606.29600},
  author = {Xiaohao Xu and Feng Xue and Xiang Li and Haowei Li and Shusheng Yang and Tianyi Zhang and Matthew Johnson-Roberson and Xiaonan Huang},
  booktitle = {European Conference on Computer Vision},
}

@article{ref028,
  url = {https://arxiv.org/abs/1907.01341},
  title = {{Towards Robust Monocular Depth Estimation: Mixing Datasets for Zero-Shot Cross-Dataset Transfer}},
  author = {René Ranftl and Katrin Lasinger and David Hafner and Konrad Schindler and Vladlen Koltun},
  journal = {IEEE Transactions on Pattern Analysis and Machine Intelligence},
  year = {2022},
  volume = {44},
  number = {3},
}

@inproceedings{ref029,
  title = {{NeWCRFs: Neural Window Fully-connected CRFs for Monocular Depth Estimation}},
  author = {Weihao Yuan and Xiaodong Gu and Zuozhuo Dai and Siyu Zhu and Ping Tan},
  year = {2022},
  booktitle = {Proceedings of the IEEE/CVF Conference on Computer Vision and Pattern Recognition},
  url = {https://arxiv.org/abs/2203.01502},
}

@misc{ref030,
  title = {{ZoeDepth: Zero-shot Transfer by Combining Relative and Metric Depth}},
  author = {Shariq Farooq Bhat and others},
  year = {2023},
  url = {https://arxiv.org/abs/2302.12288},
  eprint = {2302.12288},
  archivePrefix = {arXiv},
  howpublished = {arXiv preprint arXiv:2302.12288},
}

@inproceedings{ref031,
  title = {{Metric3D: Towards Zero-shot Metric 3D Prediction from a Single Image}},
  author = {Wei Yin and Chi Zhang and Hao Chen and Zhipeng Cai and Gang Yu and Kaixuan Wang and Xiaozhi Chen and Chunhua Shen},
  year = {2023},
  booktitle = {Proceedings of the IEEE/CVF International Conference on Computer Vision},
  url = {https://arxiv.org/abs/2307.10984},
}

@inproceedings{ref032,
  title = {{UniDepth: Universal Monocular Metric Depth Estimation}},
  author = {Luigi Piccinelli and Yung-Hsu Yang and Christos Sakaridis and Mattia Segu and Siyuan Li and Luc Van Gool and Fisher Yu},
  year = {2024},
  booktitle = {Proceedings of the IEEE/CVF Conference on Computer Vision and Pattern Recognition},
  url = {https://arxiv.org/abs/2403.18913},
}

@inproceedings{ref033,
  title = {{Depth Pro: Sharp Monocular Metric Depth in Less Than a Second}},
  author = {Aleksei Bochkovskii and Amaël Delaunoy and Hugo Germain and Marcel Santos and Yichao Zhou and Stephan R. Richter and Vladlen Koltun},
  year = {2025},
  booktitle = {International Conference on Learning Representations},
  url = {https://arxiv.org/abs/2410.02073},
}

@inproceedings{ref034,
  title = {{Depth Anything: Unleashing the Power of Large-Scale Unlabeled Data}},
  author = {Lihe Yang and others},
  year = {2024},
  booktitle = {Proceedings of the IEEE/CVF Conference on Computer Vision and Pattern Recognition},
  url = {https://arxiv.org/abs/2401.10891},
}

@inproceedings{ref035,
  title = {{Repurposing Diffusion-Based Image Generators for Monocular Depth Estimation}},
  author = {Bingxin Ke and others},
  year = {2024},
  booktitle = {Proceedings of the IEEE/CVF Conference on Computer Vision and Pattern Recognition},
  url = {https://arxiv.org/abs/2312.02145},
}

@inproceedings{ref037,
  title = {{ClearPose: Large-scale Transparent Object Dataset and Benchmark}},
  author = {Xiaotong Chen and Huijie Zhang and Zeren Yu and Anthony Opipari and Odest Chadwicke Jenkins},
  year = {2022},
  url = {https://arxiv.org/abs/2203.03890},
  eprint = {2203.03890},
  archivePrefix = {arXiv},
  booktitle = {European Conference on Computer Vision},
}

@inproceedings{ref047,
  title = {{LayeredFlow: A Real-World Benchmark for Non-Lambertian Multi-Layer Optical Flow}},
  author = {Hongyu Wen and Erich Liang and Jia Deng},
  year = {2024},
  url = {https://arxiv.org/abs/2409.05688},
  eprint = {2409.05688},
  archivePrefix = {arXiv},
  booktitle = {European Conference on Computer Vision},
  note = {\url{https://layeredflow.cs.princeton.edu/}},
}

@misc{ref048,
  title = {{Multi-Label Stereo Matching for Transparent Scene Depth Estimation}},
  author = {Zhidan Liu and Chengtang Yao and Jiaxi Zeng and Yuwei Wu and Yunde Jia},
  year = {2025},
  url = {https://arxiv.org/abs/2505.14008},
  eprint = {2505.14008},
  archivePrefix = {arXiv},
  howpublished = {arXiv preprint arXiv:2505.14008},
}

@inproceedings{ref050,
  title = {{Learning Depth Estimation for Transparent and Mirror Surfaces}},
  author = {Alex Costanzino and Pierluigi Zama Ramirez and Matteo Poggi and Fabio Tosi and Stefano Mattoccia and Luigi Di Stefano},
  year = {2023},
  booktitle = {Proceedings of the IEEE/CVF International Conference on Computer Vision},
  url = {https://arxiv.org/abs/2307.15052},
}

@inproceedings{ref051,
  title = {{Towards Robust Monocular Depth Estimation in Non-Lambertian Surfaces}},
  author = {Junrui Zhang and Jiaqi Li and Yachuan Huang and Yiran Wang and Jinghong Zheng and Liao Shen and Zhiguo Cao},
  year = {2025},
  url = {https://link.springer.com/chapter/10.1007/978-3-031-91569-7_12},
  booktitle = {Computer Vision -- ECCV 2024 Workshops},
  pages = {175--189},
  doi = {10.1007/978-3-031-91569-7_12},
}

@inproceedings{ref052,
  title = {{RGB-D Local Implicit Function for Depth Completion of Transparent Objects}},
  author = {Luyang Zhu and Arsalan Mousavian and Yu Xiang and Hammad Mazhar and Jozef van Eenbergen and Shoubhik Debnath and Dieter Fox},
  year = {2021},
  booktitle = {Proceedings of the IEEE/CVF Conference on Computer Vision and Pattern Recognition},
  pages = {4649--4658},
  url = {https://openaccess.thecvf.com/content/CVPR2021/html/Zhu_RGB-D_Local_Implicit_Function_for_Depth_Completion_of_Transparent_Objects_CVPR_2021_paper.html},
}

@inproceedings{ref053,
  title = {{GeoWizard: Unleashing the Diffusion Priors for 3D Geometry Estimation from a Single Image}},
  author = {Xiao Fu and Wei Yin and Mu Hu and Kaixuan Wang and Yuexin Ma and Ping Tan and Shaojie Shen and Dahua Lin and Xiaoxiao Long},
  year = {2024},
  booktitle = {European Conference on Computer Vision},
  url = {https://arxiv.org/abs/2403.12013},
}

@inproceedings{ref054,
  title = {{Seeing Through the Glass: Neural 3D Reconstruction of Object Inside a Transparent Container}},
  author = {Jinguang Tong and Sundaram Muthu and Fahira Afzal Maken and Chuong Nguyen and Hongdong Li},
  year = {2023},
  url = {https://arxiv.org/abs/2303.13805},
  booktitle = {Proceedings of the IEEE/CVF Conference on Computer Vision and Pattern Recognition},
}

@article{ref055,
  title = {{Marigold V2: Revisiting Diffusion Transformers for Monocular Depth Estimation}},
  author = {Igor Pavlovic and Thiemo Wandel and Anton Obukhov and Luca Bartolomei and Andrey Davydov and Fabio Tosi and Matteo Poggi and Sabine Süsstrunk and Dengxin Dai},
  url = {https://arxiv.org/abs/2609.08084},
  note = {\url{https://github.com/huawei-bayerlab/marigold-v2}},
  journal = {ACM Transactions on Graphics},
  year = {2026},
  volume = {45},
  number = {6},
  doi = {10.1145/3842528},
}

@inproceedings{ref056,
  title = {{DFormerv2: Geometry Self-Attention for RGBD Semantic Segmentation}},
  author = {Bo-Wen Yin and Jiao-Long Cao and Ming-Ming Cheng and Qibin Hou},
  year = {2025},
  url = {https://arxiv.org/abs/2504.04701},
  eprint = {2504.04701},
  archivePrefix = {arXiv},
  booktitle = {Proceedings of the IEEE/CVF Conference on Computer Vision and Pattern Recognition},
}

@article{ref060,
  title = {{Axial Attention in Multidimensional Transformers}},
  author = {Jonathan Ho and Nal Kalchbrenner and Dirk Weissenborn and Tim Salimans},
  year = {2019},
  url = {https://arxiv.org/abs/1912.12180},
  eprint = {1912.12180},
  archivePrefix = {arXiv},
  howpublished = {arXiv preprint, 2019},
  journal = {arXiv preprint arXiv:1912.12180},
}

@inproceedings{ref063,
  title = {{SegFormer: Simple and Efficient Design for Semantic Segmentation with Transformers}},
  author = {Enze Xie and Wenhai Wang and Zhiding Yu and Anima Anandkumar and Jose M. Alvarez and Ping Luo},
  year = {2021},
  url = {https://arxiv.org/abs/2105.15203},
  eprint = {2105.15203},
  archivePrefix = {arXiv},
  booktitle = {Advances in Neural Information Processing Systems},
}

@article{ref067,
  author = {Lénaïc Chizat and Gabriel Peyré and Bernhard Schmitzer and François-Xavier Vialard},
  url = {https://arxiv.org/abs/1607.05816},
  title = {{Scaling Algorithms for Unbalanced Optimal Transport Problems}},
  journal = {Mathematics of Computation},
  year = {2018},
  volume = {87},
  number = {314},
  pages = {2563--2609},
  doi = {10.1090/mcom/3303},
}

@inproceedings{ref069,
  title = {{GeoRemover: Removing Objects and Their Causal Visual Artifacts}},
  author = {Zixin Zhu and Haoxiang Li and Xuelu Feng and He Wu and Chunming Qiao and Junsong Yuan},
  year = {2025},
  url = {https://arxiv.org/abs/2509.18538},
  booktitle = {Advances in Neural Information Processing Systems},
}

@inproceedings{ref071,
  title = {{SPIn-NeRF: Multiview Segmentation and Perceptual Inpainting with Neural Radiance Fields}},
  author = {Ashkan Mirzaei and Tristan Aumentado-Armstrong and Konstantinos G. Derpanis and Jonathan Kelly and Marcus A. Brubaker and Igor Gilitschenski and Alex Levinshtein},
  year = {2023},
  url = {https://arxiv.org/abs/2211.12254},
  eprint = {2211.12254},
  archivePrefix = {arXiv},
  booktitle = {Proceedings of the IEEE/CVF Conference on Computer Vision and Pattern Recognition},
}

@article{ref072,
  title = {{OR-NeRF: Object Removing from 3D Scenes Guided by Multiview Segmentation with Neural Radiance Fields}},
  author = {Youtan Yin and Zhoujie Fu and Fan Yang and Guosheng Lin},
  year = {2023},
  url = {https://arxiv.org/abs/2305.10503},
  eprint = {2305.10503},
  archivePrefix = {arXiv},
  howpublished = {arXiv preprint, 2023},
  journal = {arXiv preprint arXiv:2305.10503},
  note = {\url{https://ornerf.github.io/}},
}

@inproceedings{ref073,
  title = {{Clutter Detection and Removal in 3D Scenes with View-Consistent Inpainting}},
  author = {Fangyin Wei and Thomas Funkhouser and Szymon Rusinkiewicz},
  year = {2023},
  url = {https://arxiv.org/abs/2304.03763},
  eprint = {2304.03763},
  archivePrefix = {arXiv},
  booktitle = {Proceedings of the IEEE/CVF International Conference on Computer Vision},
}

@article{ref074,
  title = {{UniDepthV2: Universal Monocular Metric Depth Estimation Made Simpler}},
  author = {Luigi Piccinelli and Christos Sakaridis and Yung-Hsu Yang and Mattia Segu and Siyuan Li and Wim Abbeloos and Luc Van Gool},
  year = {2026},
  url = {https://ieeexplore.ieee.org/document/11224609/},
  journal = {IEEE Transactions on Pattern Analysis and Machine Intelligence},
  volume = {48},
  number = {3},
  pages = {2354--2367},
  doi = {10.1109/TPAMI.2025.3628473},
}

@inproceedings{ref075,
  title = {{Depth Anything 3: Recovering the Visual Space from Any Views}},
  author = {Haotong Lin and Sili Chen and Jun Hao Liew and Donny Y. Chen and Zhenyu Li and Yang Zhao and Sida Peng and Hengkai Guo and Xiaowei Zhou and Guang Shi and Jiashi Feng and Bingyi Kang},
  url = {https://proceedings.iclr.cc/paper_files/paper/2026/hash/e4cd50120b6d7e8daff1749d6bbaa889-Abstract-Conference.html},
  booktitle = {International Conference on Learning Representations},
  year = {2026},
}

@misc{ref076,
  title = {{Distill Any Depth: Distillation Creates a Stronger Monocular Depth Estimator}},
  author = {Xiankang He and Dongyan Guo and Hongji Li and Ruibo Li and Ying Cui and Chi Zhang},
  year = {2025},
  eprint = {2502.19204},
  archivePrefix = {arXiv},
  url = {https://arxiv.org/abs/2502.19204},
  howpublished = {arXiv preprint arXiv:2502.19204},
}

@article{ref077,
  title = {{DepthMaster: Taming Diffusion Models for Monocular Depth Estimation}},
  author = {Ziyang Song and Zerong Wang and Bo Li and Hao Zhang and Ruijie Zhu and Li Liu and Peng-Tao Jiang and Tianzhu Zhang},
  url = {https://arxiv.org/abs/2501.02576},
  journal = {IEEE Transactions on Circuits and Systems for Video Technology},
  year = {2026},
  doi = {10.1109/TCSVT.2026.3681436},
}

@inproceedings{ref078,
  title = {{Lotus: Diffusion-based Visual Foundation Model for High-quality Dense Prediction}},
  author = {Jing He and Haodong Li and Wei Yin and Yixun Liang and Leheng Li and Kaiqiang Zhou and Hongbo Zhang and Bingbing Liu and Ying-Cong Chen},
  url = {https://arxiv.org/abs/2409.18124},
  booktitle = {International Conference on Learning Representations},
  year = {2025},
}

@inproceedings{ref079,
  title = {{Pixel-Perfect Depth with Semantics-Prompted Diffusion Transformers}},
  author = {Gangwei Xu and Haotong Lin and Hongcheng Luo and Xianqi Wang and Jingfeng Yao and Lianghui Zhu and Yuechuan Pu and Cheng Chi and Haiyang Sun and Bing Wang and Guang Chen and Hangjun Ye and Sida Peng and Xin Yang},
  year = {2025},
  url = {https://arxiv.org/abs/2510.07316},
  booktitle = {Advances in Neural Information Processing Systems},
}

@article{ref080,
  title = {{Metric3Dv2: A Versatile Monocular Geometric Foundation Model for Zero-shot Metric Depth and Surface Normal Estimation}},
  author = {Mu Hu and Wei Yin and Chi Zhang and Zhipeng Cai and Xiaoxiao Long and Kaixuan Wang and Hao Chen and Gang Yu and Chunhua Shen and Shaojie Shen},
  url = {https://arxiv.org/abs/2404.15506},
  journal = {IEEE Transactions on Pattern Analysis and Machine Intelligence},
  year = {2024},
  volume = {46},
  number = {12},
  pages = {10579--10596},
  doi = {10.1109/TPAMI.2024.3444912},
}

@misc{ref081,
  title = {{DepthLab: From Partial to Complete}},
  author = {Zhiheng Liu and Ka Leong Cheng and Qiuyu Wang and Shuzhe Wang and Hao Ouyang and Bin Tan and Kai Zhu and Yujun Shen and Qifeng Chen and Ping Luo},
  year = {2024},
  eprint = {2412.18153},
  archivePrefix = {arXiv},
  url = {https://arxiv.org/abs/2412.18153},
  howpublished = {arXiv preprint arXiv:2412.18153},
}

@inproceedings{ref082,
  title = {{A Task is Worth One Word: Learning with Task Prompts for High-Quality Versatile Image Inpainting}},
  author = {Junhao Zhuang and Yanhong Zeng and Wenran Liu and Chun Yuan and Kai Chen},
  url = {https://arxiv.org/abs/2312.03594},
  booktitle = {European Conference on Computer Vision},
  year = {2024},
}

@inproceedings{ref083,
  title = {{BrushNet: A Plug-and-Play Image Inpainting Model with Decomposed Dual-Branch Diffusion}},
  author = {Xuan Ju and Xian Liu and Xintao Wang and Yuxuan Bian and Ying Shan and Qiang Xu},
  url = {https://arxiv.org/abs/2403.06976},
  booktitle = {European Conference on Computer Vision},
  year = {2024},
}

@inproceedings{ref084,
  title = {{3D Photography Using Context-Aware Layered Depth Inpainting}},
  author = {Meng-Li Shih and Shih-Yang Su and Johannes Kopf and Jia-Bin Huang},
  url = {https://arxiv.org/abs/2004.04727},
  booktitle = {Proceedings of the IEEE/CVF Conference on Computer Vision and Pattern Recognition},
  year = {2020},
  pages = {8028--8038},
}

@misc{ref085,
  title = {{PXDepth: Pixel-Space Modeling for Structure Preserving Monocular Depth Estimation}},
  author = {Zhiyuan Yuan and Guanying Chen and Lingteng Qiu and Ruimao Zhang and Shuguang Cui and Xiaochun Cao},
  year = {2026},
  eprint = {2608.16984},
  archivePrefix = {arXiv},
  url = {https://arxiv.org/abs/2608.16984},
  howpublished = {arXiv preprint arXiv:2608.16984},
}

@inproceedings{sam3,
  title = {{SAM 3: Segment Anything with Concepts}},
  author = {Nicolas Carion and Laura Gustafson and Yuan-Ting Hu and Shoubhik Debnath and Ronghang Hu and Didac Suris and Chaitanya Ryali and Kalyan Vasudev Alwala and Haitham Khedr and Andrew Huang and Jie Lei and Tengyu Ma and Baishan Guo and Arpit Kalla and Markus Marks and Joseph Greer and Meng Wang and Peize Sun and Roman Rädle and Triantafyllos Afouras and Effrosyni Mavroudi and Katherine Xu and Tsung-Han Wu and Yu Zhou and Liliane Momeni and Rishi Hazra and Shuangrui Ding and Sagar Vaze and Francois Porcher and Feng Li and Siyuan Li and Aishwarya Kamath and Ho Kei Cheng and Piotr Dollár and Nikhila Ravi and Kate Saenko and Pengchuan Zhang and Christoph Feichtenhofer},
  year = {2026},
  url = {https://proceedings.iclr.cc/paper_files/paper/2026/hash/e0982cbc81401df3430ee1ff780dc7a2-Abstract-Conference.html},
  booktitle = {International Conference on Learning Representations},
}

@inproceedings{moge2025,
  title = {{MoGe: Unlocking Accurate Monocular Geometry Estimation for Open-Domain Images with Optimal Training Supervision}},
  author = {Wang, Ruicheng and Xu, Sicheng and Dai, Cassie and Xiang, Jianfeng and Deng, Yu and Tong, Xin and Yang, Jiaolong},
  booktitle = {Proceedings of the IEEE/CVF Conference on Computer Vision and Pattern Recognition},
  year = {2025},
  pages = {5261--5271},
  url = {https://openaccess.thecvf.com/content/CVPR2025/html/Wang_MoGe_Unlocking_Accurate_Monocular_Geometry_Estimation_for_Open-Domain_Images_with_CVPR_2025_paper.html},
}
}
\onecolumn
\appendix
\setcounter{figure}{0}
\setcounter{table}{0}
\setcounter{equation}{0}
\renewcommand{\theHfigure}{supp.\arabic{figure}}
\renewcommand{\theHtable}{supp.\arabic{table}}
\renewcommand{\theHequation}{supp.\arabic{equation}}
\renewcommand{\thefigure}{S\arabic{figure}}
\renewcommand{\thetable}{S\arabic{table}}
\renewcommand{\theequation}{S\arabic{equation}}
\renewcommand{\thesection}{\Alph{section}}
\captionsetup{hypcap=false}
\newcommand{\figref}[1]{\hyperref[#1]{Fig.~\ref*{#1}}}
{\centering\Large\textbf{\thetitle}\\
\vspace{0.5em}Supplementary Material\\
\vspace{1.0em}\par}
\section{Transfer and Generalization}

Figures~\ref{fig:supp-42k} and~\ref{fig:supp-layereddepth} show additional synthetic comparisons. On GeoLayerLast-42K, our model preserves opaque contents and recovers continuous surfaces with fewer glass-shaped artifacts. Results on LayeredDepth-Syn after decoder LoRA adaptation further demonstrate transferability to a different dataset.
\par
\vspace{6pt}
\par\noindent\begin{minipage}{\textwidth}
\centerline{\includegraphics[width=\linewidth]{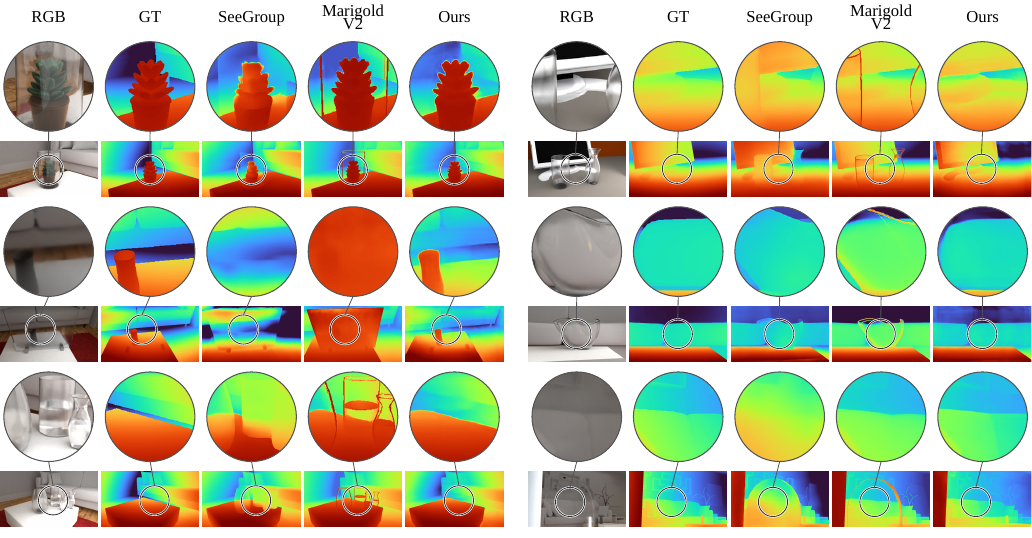}}
\captionof{figure}{\textbf{Additional comparisons on GeoLayerLast-42K.} GeoLayerLast preserves opaque contents and recovers background surfaces with fewer glass-shaped artifacts. }
\label{fig:supp-42k}
\end{minipage}\par
\vspace{7pt}
\par\noindent\begin{minipage}{\textwidth}
\centerline{\includegraphics[width=\linewidth]{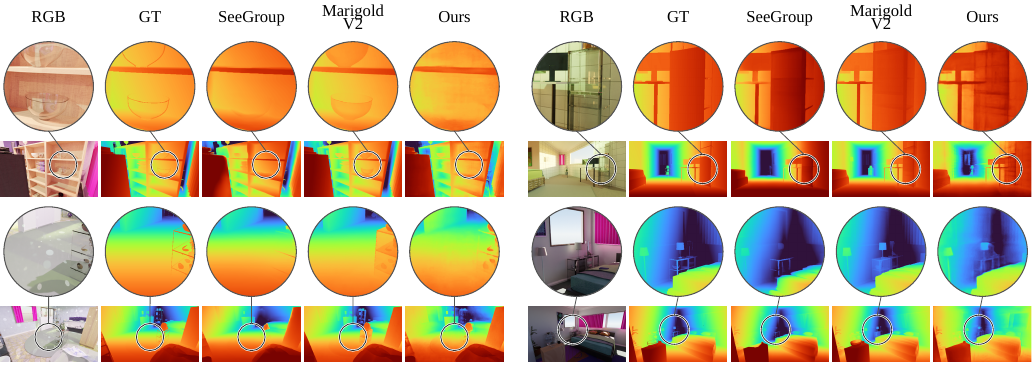}}
\captionof{figure}{\textbf{Cross-dataset adaptation on LayeredDepth-Syn.} With decoder LoRA adaptation, GeoLayerLast recovers structures behind transparent objects across different scene layouts. }
\label{fig:supp-layereddepth}
\end{minipage}\par
\vspace{6pt}

\clearpage

Figure~\ref{fig:supp-real} shows generalization to real-world images. GeoLayerLast preserves objects behind glass and reduces residual vessel contours, recovering more continuous surfaces despite differences in materials, lighting, and scene layouts from the synthetic training data.
\par
\vspace{6pt}
\par\noindent\begin{minipage}{\textwidth}
\centerline{\includegraphics[width=\linewidth]{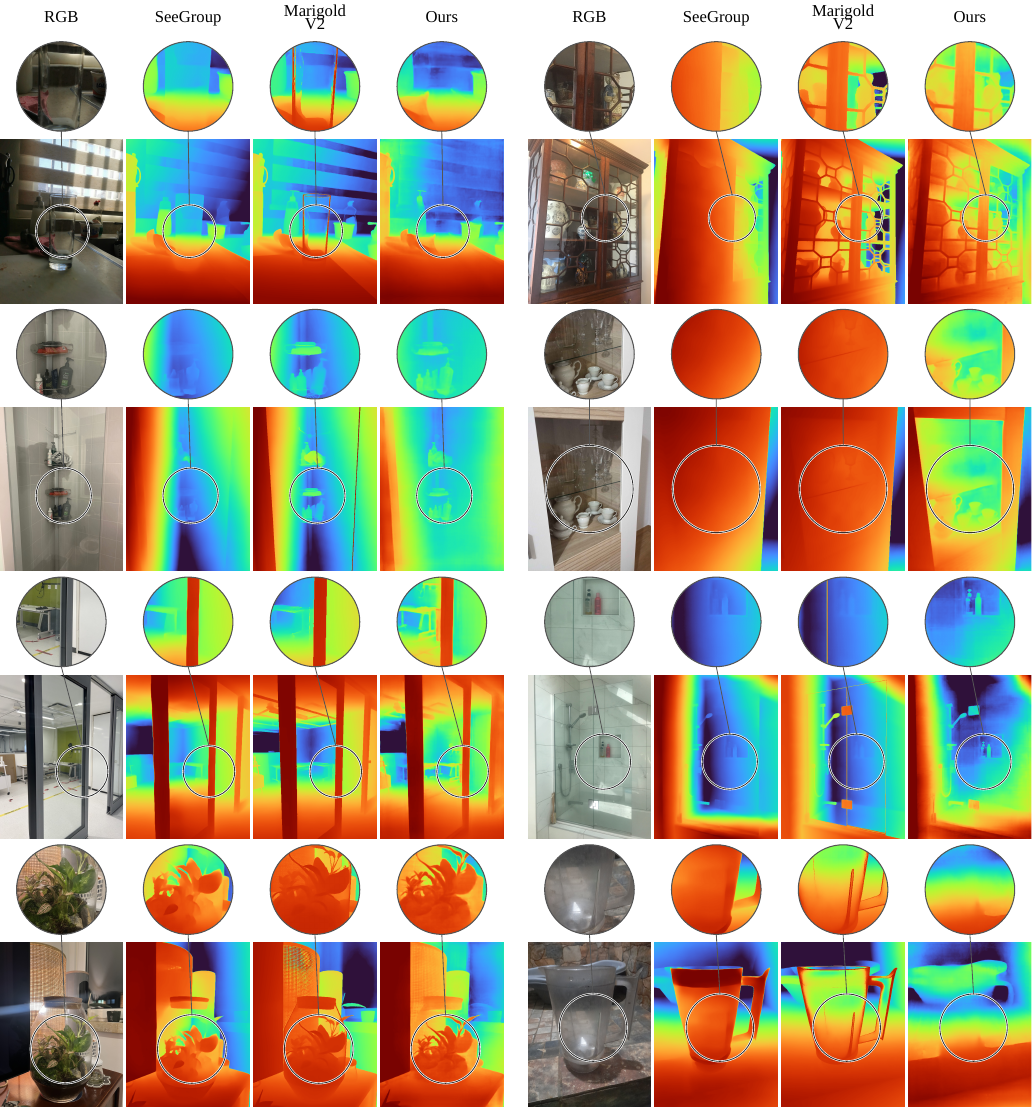}}
\captionof{figure}{\textbf{Generalization to real-world images.} Examples include glass cabinets, doors, a shower enclosure, and transparent containers. GeoLayerLast preserves objects visible through glass and reduces transparent-object contours, supporting its generalization to real-world scenes. }
\label{fig:supp-real}
\end{minipage}\par
\vspace{6pt}

\par

\clearpage
\section{Evaluation Protocol}

Predictions are restored to native GT resolution before alignment and scoring. For GeoLayerLast, we remove letterbox padding, then use bilinear interpolation with aligned corners. GT is not resized. Finite GT depths in $(0.001,20)$\,m are valid. On GeoLayerLast-42K, log-RANSAC fits $\log(D+10^{-6})=a\log(\widehat D+10^{-6})+b$, with 1,000 maximum trials and seed 42. Inverse-transformed predictions follow PPD clipping to $[0.001,D_{\max}]$, where $D_{\max}$ is the maximum fitting GT depth. On LayeredDepth-Syn, SeeGroup's least-squares routine fits scale and shift in linear depth. Metrics are computed per image and then averaged, giving each image equal weight.
\par
\section{Feature Transformation and RGB Reconstruction}




We examine whether GeoMapper recovers useful features before depth decoding. Figure~\ref{fig:supp-features} compares source and transformed features with teacher features from the paired image without transparent objects. Lower cosine errors in the illustrated regions support GeoMapper's role in feature recovery. We further train only an auxiliary RGB head while keeping the submitted depth model, including GeoMapper, frozen. The paired image without transparent objects serves as the RGB target. Charbonnier and image-gradient losses supervise appearance and local structure. Synthetic and real reconstructions (Figs.~\ref{fig:supp-rgb} and~\ref{fig:supp-rgb-real}) retain background structures and opaque contents, further supporting the usefulness of the transformed features.
\par
\vspace{6pt}
\par\noindent\begin{minipage}{\textwidth}
\includegraphics[width=\linewidth]{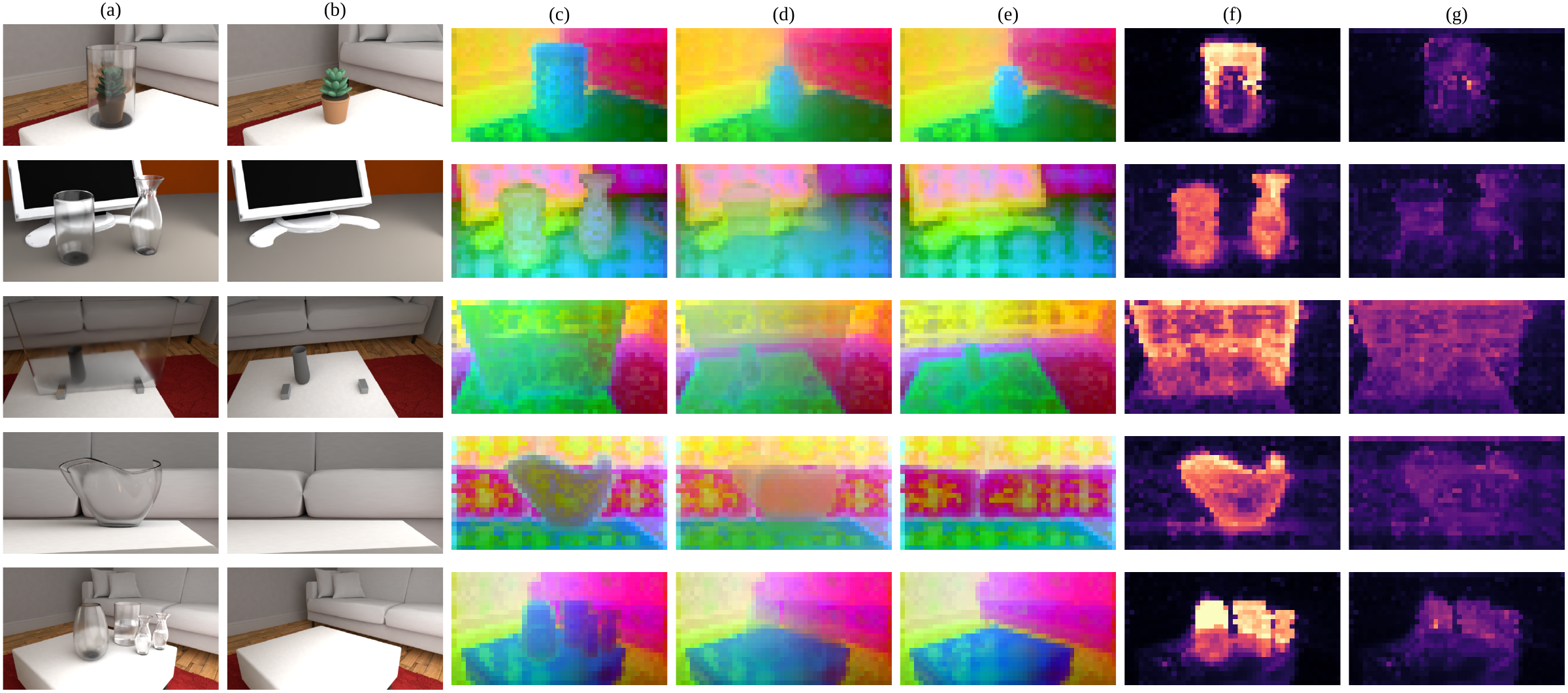}
\captionof{figure}{\textbf{Layer-last feature transformation.} (a) Input RGB. (b) Paired RGB. (c) Source features. (d) Transformed features. (e) Teacher features. (f) Source-to-teacher cosine error. (g) Transformed-to-teacher cosine error.}
\label{fig:supp-features}
\end{minipage}\par
\vspace{8pt}
\par\noindent\begin{minipage}{\textwidth}
\centerline{\includegraphics[width=\linewidth]{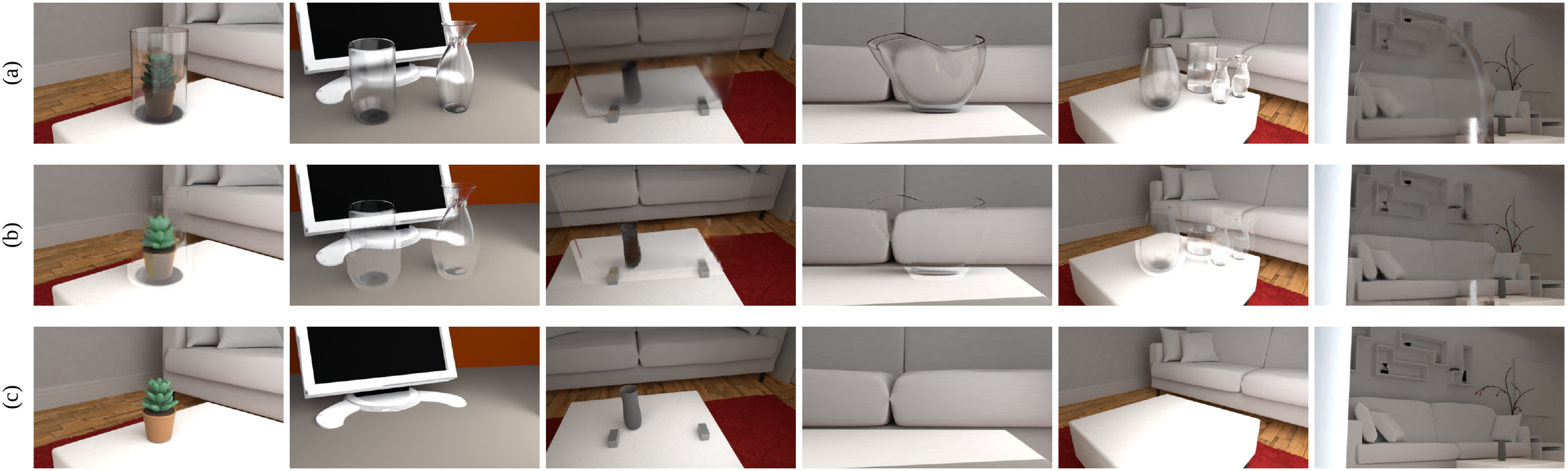}}
\captionof{figure}{\textbf{Auxiliary RGB reconstruction on GeoLayerLast-42K.} Rows: (a) input RGB, (b) reconstruction, and (c) paired RGB without transparent objects.}
\label{fig:supp-rgb}
\end{minipage}\par

\clearpage
\vspace*{0pt}
\par\noindent\begin{minipage}{\textwidth}
\includegraphics[width=\linewidth]{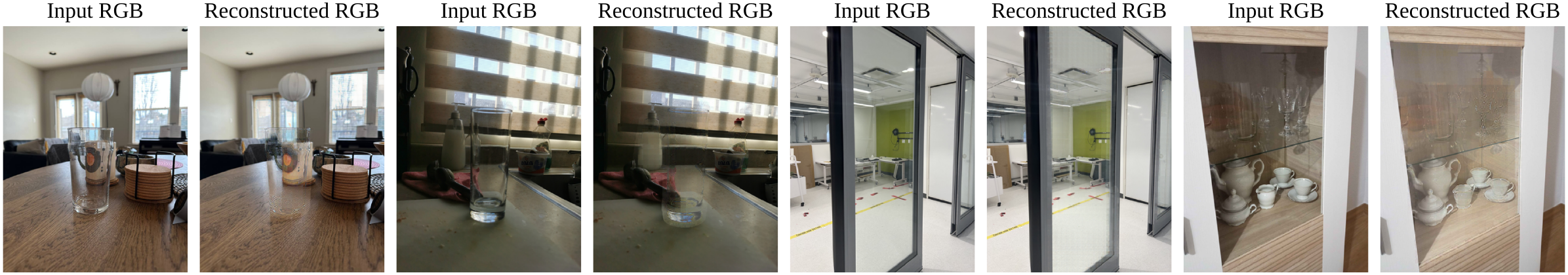}
\captionof{figure}{\textbf{Auxiliary RGB reconstruction on real images.} Each pair shows the input followed by the reconstruction.}
\label{fig:supp-rgb-real}
\end{minipage}\par

\section{Layer-Last Target Construction}

For LayeredDepth-Syn, we process the supplied depth entries in order. The target starts with $d_1$. Each subsequent entry overwrites a pixel only if the new depth is finite and positive. Otherwise, the preceding value remains. In \figref{fig:supp-target}, later entries progressively update the region behind the bowls while preserving other pixels. Thus, the final target uses the last valid entry at each pixel, which can have different indices across the image. It is not a fixed $l_8$ map.
\par
\par\noindent\begin{minipage}{\textwidth}
\includegraphics[width=\linewidth]{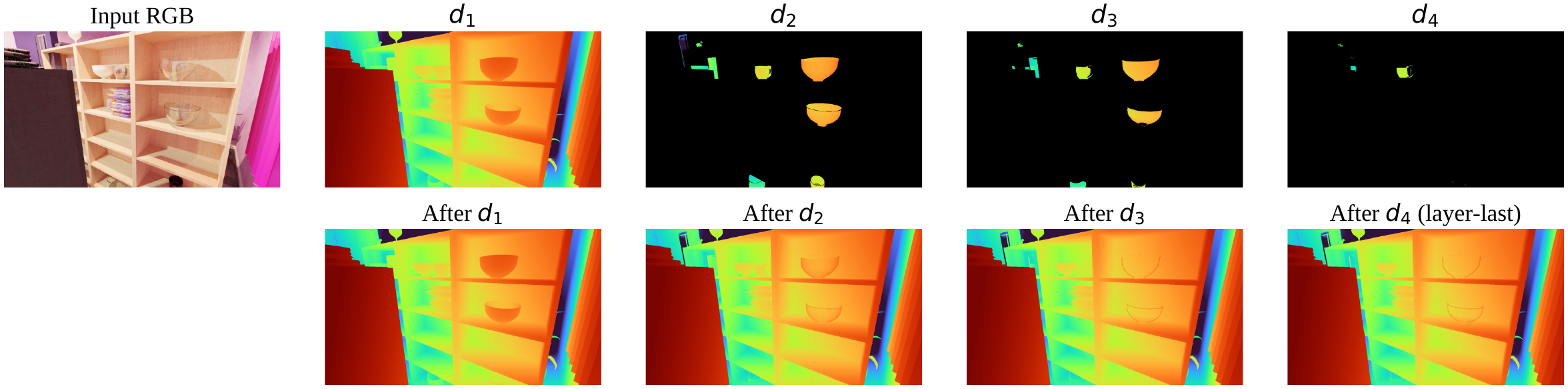}
\captionof{figure}{\textbf{Constructing a layer-last target from LayeredDepth-Syn.} Top: RGB and available depth layers. Bottom: successive target updates. Black denotes invalid depth.}
\label{fig:supp-target}
\end{minipage}\par
\section{Limitations}

The remaining limitations of our method concern scene complexity, the precision of transformed features, and the quality of mask guidance.

\emph{Complex scenes.} Dense glass and strong distortion can obscure evidence, leaving residual contours or merged structures.

\emph{Feature precision and compatibility.} Transformed features may lack the precision needed to preserve fine boundaries, small objects, and textures. They may also be incompatible with unchanged features outside the mask, leading to depth discontinuities where the two meet.

\emph{Mask quality.} The model depends on accurate masks. Masks that miss transparent-object boundaries or contain holes leave parts of the object without recovery guidance, which can severely degrade the predicted depth (Fig.~\ref{fig:supp-mask-failure}).
\par

\par\noindent\begin{minipage}{\textwidth}
\includegraphics[width=\linewidth]{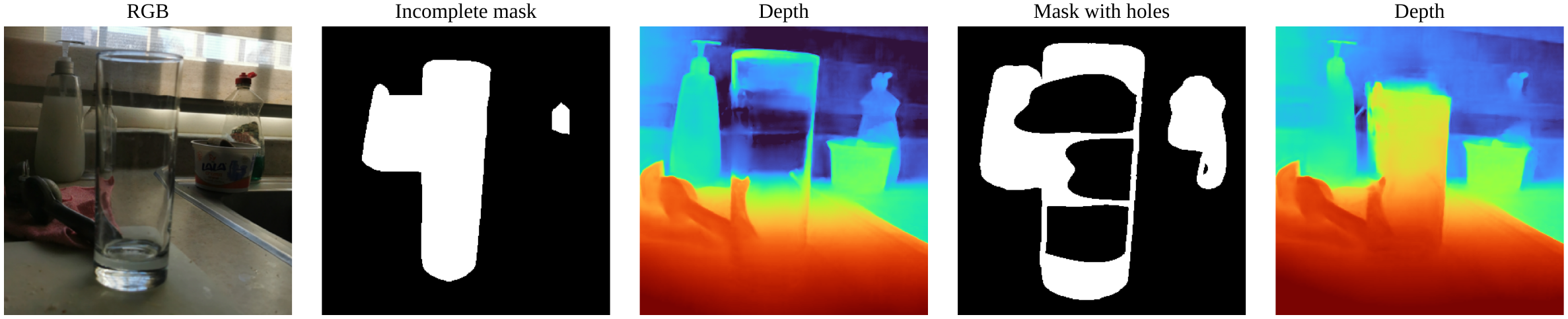}
\captionof{figure}{\textbf{Failures with low-quality mask guidance.} Two examples show the effects of missing boundary coverage and holes within the mask. Both leave parts of the transparent object uncovered, causing residual glass contours and depth discontinuities.}
\label{fig:supp-mask-failure}
\end{minipage}\par

\end{document}